\documentclass[10pt]{article}

\usepackage{midrobo}

\title{MidRobo: Verifiable Data Synthesis and Mid-Training for Embodied Coding Agents}

\author{%
\mbox{\textbf{Hengyu Shi}\textsuperscript{1,*}}\hspace{0.8em}%
\mbox{\textbf{Cuijie Xu}\textsuperscript{2,*}}\hspace{0.8em}%
\mbox{\textbf{Yaqing Sheng}\textsuperscript{1,3,*}}\hspace{0.8em}%
\mbox{\textbf{Junhao Su}\textsuperscript{1,*}}\hspace{0.8em}%
\mbox{\textbf{Tianyang Han}\textsuperscript{1,*}}\hspace{0.8em}%
\mbox{\textbf{Zheyan Wu}\textsuperscript{4}}\hspace{0.8em}%
\mbox{\textbf{Lixin Liu}\textsuperscript{5}}\\[3pt]
\mbox{\textbf{Wenhao Chen}\textsuperscript{6}}\hspace{0.8em}%
\mbox{\textbf{Kai Ma}\textsuperscript{7}}\hspace{0.8em}%
\mbox{\textbf{Xu Yang}\textsuperscript{8}}\hspace{0.8em}%
\mbox{\textbf{Hanyang Ding}\textsuperscript{8}}\hspace{0.8em}%
\mbox{\textbf{Yabing Shi}\textsuperscript{1,$\dagger$}}\hspace{0.8em}%
\mbox{\textbf{Jincheng Yu}\textsuperscript{2,$\dagger$}}\\[6pt]
{\footnotesize\color{midSlate}%
\mbox{\textsuperscript{1}SenseTime Research}\hspace{0.75em}%
\mbox{\textsuperscript{2}Tsinghua University}\hspace{0.75em}%
\mbox{\textsuperscript{3}National University of Defense Technology}\hspace{0.75em}%
\mbox{\textsuperscript{4}Sichuan Normal University}\hspace{0.75em}%
\mbox{\textsuperscript{5}The Chinese University of Hong Kong}\hspace{0.75em}%
\mbox{\textsuperscript{6}Beihang University}\hspace{0.75em}%
\mbox{\textsuperscript{7}Shanghai Jiao Tong University}\hspace{0.75em}%
\mbox{\textsuperscript{8}Independent Researcher}}\\[4pt]
{\scriptsize\color{midSlate}%
\textsuperscript{*}Equal contribution.\hspace{0.9em}%
\textsuperscript{$\dagger$}Corresponding authors (\href{mailto:shiyabing@sensetime.com}{\texttt{shiyabing@sensetime.com}}).}%
}

\reportdate{}
\reportlinks{%
\textbf{\color{midNavy}Project:}~\href{https://humyushi.github.io/MidRobo/}{\texttt{humyushi.github.io/MidRobo}}\hspace{0.9em}$\cdot$\hspace{0.9em}%
\textbf{\color{midNavy}Hugging Face:}~\href{https://huggingface.co/perkzzzz/MidRobo}{\texttt{huggingface.co/perkzzzz/MidRobo}}\hspace{0.9em}$\cdot$\hspace{0.9em}%
\textbf{\color{midNavy}GitHub:}~\href{https://github.com/HumyuShi/MidRobo}{\texttt{github.com/HumyuShi/MidRobo}}%
}

\reportabstract{%
Pre-trained multimodal foundation models excel at visual reasoning and coding, making executable code a natural hardware-agnostic interface for robot control. Yet general pre-training involves no physical robot interaction. Models are rarely trained to map visual observations into closed-loop 3D action trajectories or adapt to execution feedback, leaving a wide distribution gap before physical manipulation. Existing Vision-Language-Action (VLA) models and open-weight robot agents largely rely on teacher distillation or in-domain post-training coupled to target evaluation setups to cross this gap alone, limiting transfer across morphologies and unseen perturbations.

We present \textbf{MidRobo}, an embodied mid-training framework that bridges general pre-training and downstream post-training. To turn heterogeneous robot logs into efficient closed-loop supervision, MidRobo compiles trajectories into boilerplate-free, \textbf{loop-compacted executable Python} with a switchable \textbf{dual-mode reasoning} interface. Stripping wrapper boilerplate cuts token overhead and folding smooth free-space motions into standard loops compresses visual round-trips, while contact and recovery phases retain turn-by-turn feedback. Using exclusively public open-source data, we normalize 50 robot embodiments from an $\sim$80B raw pool into a verified 4.45B four-pillar corpus (embodied execution, online failure reflection, spatial and visual understanding, and general code), followed by 0.37B zero-repeat cosine annealing. From a single unified checkpoint, MidRobo performs cross-embodiment manipulation out of the box and improves downstream supervised fine-tuning, selective on-demand reasoning, and online reinforcement learning across unseen perturbations, while strengthening spatial-visual perception without eroding general multimodal understanding.
}

\begin{document}

\makemidrobotitle

\section{Introduction}
\label{sec:intro}

Generalist robot manipulation requires grounding spatial geometry across camera views, moving swiftly through free space while refining contact near targets, and recovering online when grasps slip or misalign. Expressing actions as executable code~\cite{liang2023code,fu2026capx,chu2026openrua} offers a natural interface for these behaviors. Unlike end-to-end Vision-Language-Action (VLA) models~\cite{brohan2023rt2,kim2024openvla,black2024pi0,bjorck2025gr00tn1} that bind multimodal backbones to embodiment-specific low-level outputs (discretized action tokens or continuous diffusion and flow heads), a code interface needs no hardware-bound decoder and expresses spatial math, loops, branching, and recovery in one program space. Yet general pre-training involves no physical robot interaction. Foundation models are trained on static perception and disembodied software rather than mapping visual observations into closed-loop 3D action trajectories or adapting online to execution feedback, leaving a wide distribution gap before physical control. Today, both VLA pipelines and open-weight robot agents largely skip intermediate training and place this entire burden on downstream post-training, relying on teacher policy distillation~\cite{fan2026captain,dai2026embodyagent} or in-domain supervised fine-tuning and online reinforcement learning coupled to target evaluation setups~\cite{guo2026fastrua,tang2026pear}. Without physical priors in the backbone, narrow post-training readily overfits training morphologies and stalls under multi-task or out-of-distribution shifts. Bridging this distribution gap calls for dedicated \textbf{embodied mid-training} before task-specific post-training begins.

Building such an embodied mid-training foundation requires jointly addressing execution granularity and data heterogeneity. One-shot open-loop programs in Code as Policies (CaP)~\cite{liang2023code} execute structured paths rapidly, yet cannot correct errors mid-execution, where unrecovered slip or misalignment can lead to irreversible task failure. Turn-by-turn Robot-Use Agents (RUAs)~\cite{chu2026openrua,tang2026pear,guo2026fastrua} enable fine-grained visual adjustments, but stepping through primitive calls across every motion segment slows execution. Meanwhile, heavy function wrappers, custom domain-specific languages (DSLs), and unconditional per-turn reasoning either inflate generation overhead or conflict with pre-trained coding priors. Practical manipulation therefore demands advancing rapidly across collision-safe regions while falling back to fine-grained closed-loop control near contact or disturbances. At the same time, although public embodied repositories are abundant~\cite{oxe2024openx,khazatsky2024droid,walke2023bridgedata,zhao2023aloha,bu2025agibot}, they remain isolated data islands across disparate robot morphologies, coordinate conventions, and recording quality that resist direct joint training. Together, these constraints motivate establishing a unified programmatic representation that expresses both continuous trajectories and discrete closed-loop actions as a common substrate to compile fragmented open-source data for embodied mid-training.

\begin{figure}[!t]
\centering
\includegraphics[width=\linewidth]{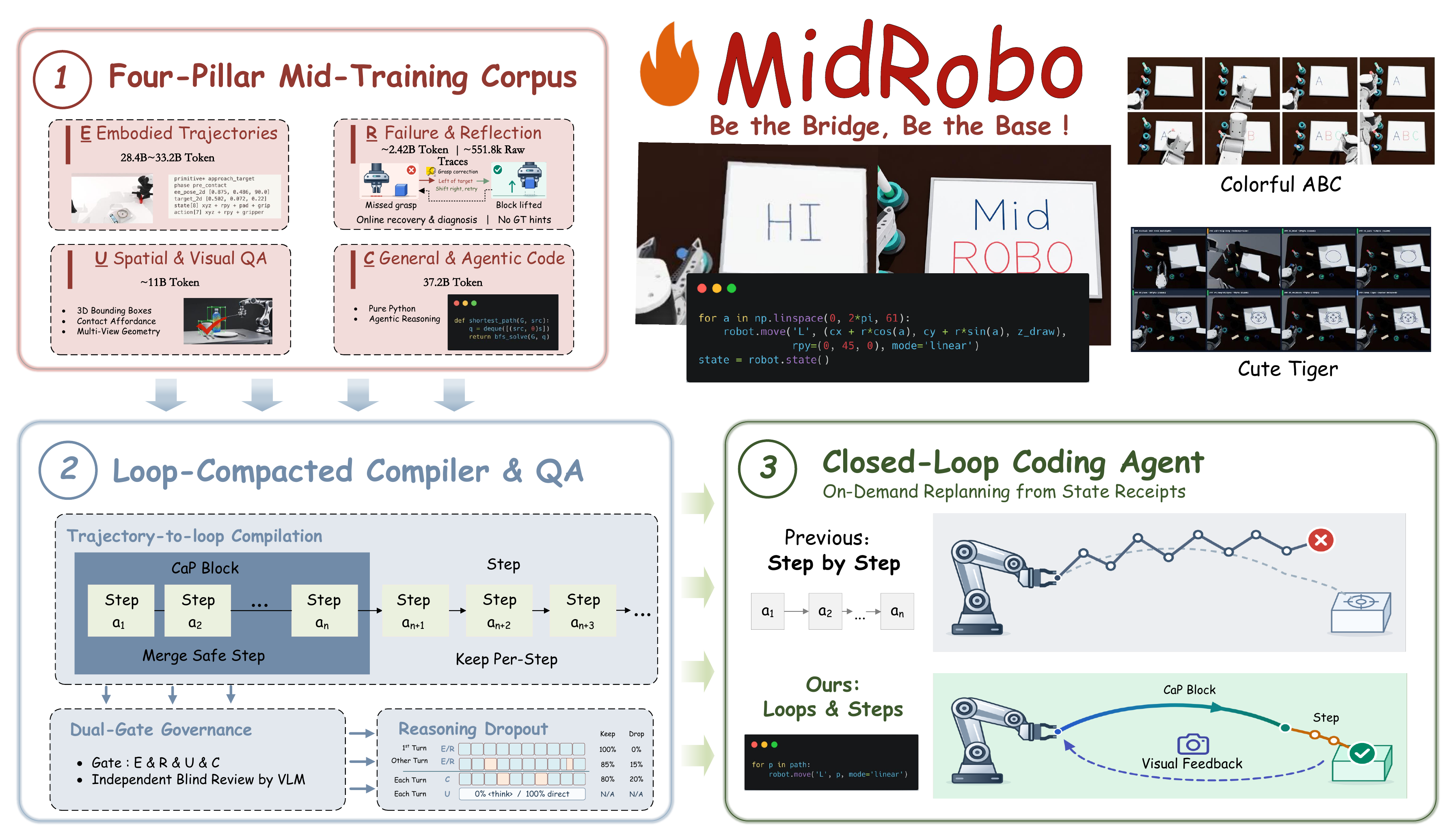}
\caption{\textbf{Overview of the MidRobo framework.} (1)~Four-pillar open-source corpus combining embodied trajectories (\texttt{E}), online failure reflections (\texttt{R}), spatial-visual QA (\texttt{U}), and code (\texttt{C}). (2)~Trajectory-to-loop compilation (\code{CaP Block} vs.\ per-step actions), dual-gate physics/VLM verification, and state-aware thinking dropout. (3)~Closed-loop coding agent alternating looped transit with visual feedback, alongside frozen-weight dual-arm whiteboard execution at top right (Appendix~\ref{app:whiteboard}).}
\label{fig:arch}
\end{figure}

To this end, we present \textbf{MidRobo} (Figure~\ref{fig:arch}), an embodied mid-training framework uniting a hybrid code representation with multi-source data compilation. At the representation level, MidRobo pairs programmatic path compactness with closed-loop feedback through boilerplate-free, \textbf{loop-compacted executable Python} and a switchable \textbf{dual-mode reasoning protocol (\code{[Thinking: on/off]})}. Stripping wrapper boilerplate reduces token generation overhead. Continuous free-space motions fold into standard Python loop blocks (\code{CaP Block}) to compress visual round-trips, whereas discrete contact and recovery steps execute turn by turn (\code{Step}) from state receipts and updated camera views. During training, state-aware thinking dropout retains \code{<think>} chains on initial planning, error, and reflection turns while partially dropping routine turns to direct output, enabling one set of weights to support both explicit multi-step planning and zero-thought reactive execution.

To unify public data islands under this representation, our compilation engine starts from an $\sim$80B-token open-source pool without proprietary teleoperation data, aligns 50 robot embodiments into canonical 3D coordinate frames with structured morphology headers, and filters out kinematic jumps, benchmark overlaps, and ungrounded offline pseudo-reflections via deterministic loop compilation, physical rules, independent VLM blind audits, and morphology rebalancing. This process yields a verified 4.45B four-pillar mid-training corpus combining embodied execution (\texttt{E}), online failure reflection (\texttt{R}), spatial and visual understanding (\texttt{U}), and general code (\texttt{C}) that regularizes program control flow. A subsequent 0.37B zero-repeat cosine annealing stage is designed to curb template overfitting and promotes conditional branching in the direct-output pathway.

Using this annealed checkpoint as a single shared initialization, we evaluate MidRobo across zero-fine-tuning manipulation, supervised fine-tuning, dual-mode closed-loop reasoning, online reinforcement learning, and public multimodal benchmarks. Out of the box, MidRobo performs closed-loop manipulation across single- and dual-arm platforms where the base model remains near zero on held-out single-arm tasks. Under supervised fine-tuning, MidRobo accelerates loss convergence and yields larger gains on high-diversity dual-arm and articulated-object suites (halving zero-score tasks on RoboTwin-250). Once fine-tuning calibrates stopping boundaries, selective on-demand reasoning further lifts spatial and long-horizon manipulation while avoiding the output bloat and premature termination caused by unconditional per-turn thinking. Under depth-free online reinforcement learning, whereas un-mid-trained baselines stall once tasks diversify or collapse toward single-turn open-loop shortcuts, MidRobo sustains multi-turn visual verification and generalizes across unseen perturbations. Across public multimodal evaluations, the mid-trained backbone also strengthens multi-view spatial and affordance grounding while preserving general multimodal understanding.

\paragraph{Contributions}
\begin{enumerate}
\item \textbf{Hybrid code interface and representation laws (Section~\ref{sec:paradigm}):} We introduce boilerplate-free loop-compacted Python with switchable dual-mode reasoning, and characterize matched-trajectory trade-offs across action granularity, visual round-trips, general coding retention, and zero-shot cross-morphology bottlenecks under narrow fine-tuning.
\item \textbf{Open-source multi-embodiment data engine and mid-training recipe (Sections~\ref{sec:data}--\ref{sec:recipe}):} We compile an $\sim$80B open-source pool across 50 robot embodiments into a verified 4.45B four-pillar mid-training corpus and a 0.37B zero-repeat annealing set.
\item \textbf{Cross-paradigm evaluation and behavioral analysis (Section~\ref{sec:eval}):} From one unified checkpoint, we demonstrate gains across zero-fine-tuning control, downstream SFT, selective on-demand dual-mode reasoning, and pure-RGB online RL across 11 unseen perturbation axes, while diagnosing how mid-training prevents open-loop RL shortcut collapse and strengthens multi-view spatial grounding without eroding general multimodal competence across 19 public benchmarks.
\end{enumerate}

\section{Control Interface and Representation Design}
\label{sec:paradigm}

\subsection{Executable Python Interface and Dual-Mode Reasoning}
\label{sec:interface}

\begin{figure}[!t]
\centering
\includegraphics[width=\linewidth]{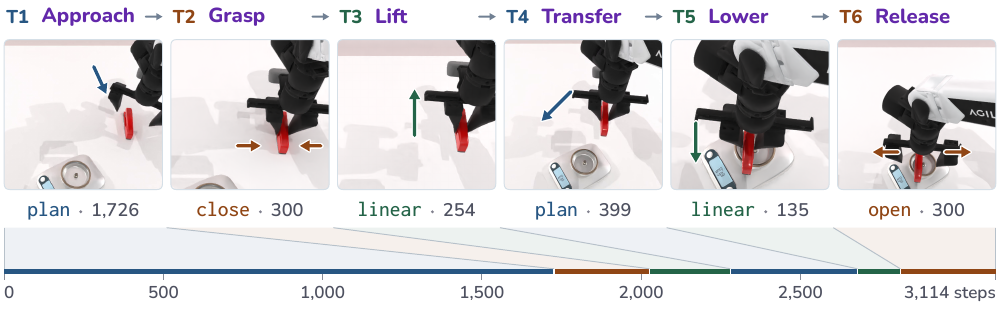}
\caption{\textbf{Hybrid-granularity closed-loop rollout on the bimanual \code{place\_object\_scale} task.} The policy uses \code{plan} for free-space approach and transfer, \code{linear} for lifting and lowering, and \code{close} and \code{open} for grasp and release. }
\label{fig:rollout}
\end{figure}

Rather than attaching discrete or continuous action heads, MidRobo uses a persistent Python execution sandbox paired with native \code{<think>} reasoning blocks as a unified control interface comprising four components (primitive definitions and verbatim training examples appear in Appendices~\ref{app:api_spec} and~\ref{app:data_showcase}):

\paragraph{Loop-Compacted Code Representation}
At each turn, conditioned on current multi-view observations and the previous execution receipt, the model emits boilerplate-free standard Python statements without synthetic wrapper templates such as \code{def window\_*} or \code{try-except} blocks. Smooth multi-waypoint free-space motions and parametric curves fold into single-turn \code{for} loops over waypoints or interpolated paths (\code{lerp}, \code{bezier}), calling single- or dual-arm motion primitives (\code{robot.move}, \code{robot.move\_both}) in macro-planning (\code{'plan'}) or Cartesian linear (\code{'linear'}) mode alongside gripper commands and \code{done()} (Figure~\ref{fig:loop_sop_showcase} and Appendix~\ref{app:api_spec}, Table~\ref{tab:app_api_spec}). After each turn, the executor returns a concise JSON receipt with execution status, object-holding feedback, and updated camera views. As shown in Figure~\ref{fig:arch} (Panels~2--3) and Figure~\ref{fig:rollout} (where \code{plan} groups collision-safe free-space macro and \code{for}-looped transit), folding safe transit into one turn advances the arms continuously without intermediate VLM pauses or extra multi-view image appends, curbing visual context growth while reserving step-by-step feedback for contact.

\paragraph{Dual-Perception Grounding Modes}
Without altering the Python motion, gripper, or control-flow grammar above, the interface mounts cleanly onto two visual-perception settings. In \textbf{depth-equipped RGB-D coordinate mode}, 3D scene coordinates derived from RGB-D perception are provided in the prompt to parameterize \code{offset} and Cartesian targets directly. In \textbf{depth-free pure-RGB visual-anchoring mode}, policies receive only raw multi-view RGB images (plus JSON end-effector receipts) and localize 3D targets via lightweight pixel-anchoring, multi-view ray-triangulation, and contact-descent primitives (\code{anchor}, \code{triangulate}, and \code{descend\_until\_contact}, detailed in Appendix~\ref{app:api_spec}, Table~\ref{tab:app_api_spec}).

\paragraph{Cross-Embodiment Specification}
Each episode begins with a structured \code{[EmbodimentSpec]} header declaring robot morphology, arm count, degrees of freedom, workspace bounds, maximum gripper opening width, and camera viewpoint names. Single-arm, tabletop bimanual, and wheeled-base or upper-body humanoid torso manipulators (operating under a stationary base) are mapped into canonical base- or world-relative coordinate frames (\code{robot\_base}, \code{arm\_base}, or \code{world}), decoupling interface syntax and coordinate conventions from any single hardware setup.

\paragraph{Dual-Mode Reasoning Interface}
To support both fast reactive control and multi-step visual planning, the protocol explicitly toggles reasoning modes via \code{[Thinking: on/off]} tags in the system prompt. When enabled, the model analyzes visual state and causal constraints inside \code{<think>...</think>} before emitting code, whereas when disabled, it bypasses the reasoning block and outputs compact Python statements directly. State-aware thinking dropout during training is detailed in Section~\ref{sec:dual_thinking}, full-scale dual-mode evaluation across 2,578 closed-loop episodes is presented in Section~\ref{sec:dual_mode_eval}, and in-training checkpoint evolution is analyzed in Appendix~\ref{app:cooling_dual_mode}.

\subsection{Design Probe: Action Format and Cross-Morphology Bottlenecks}
\label{sec:prestudy}

Before scaling to multi-billion-token mid-training, we run a lightweight pure-RGB probe fine-tuning Qwen3.8-27B (2 epochs on 4,000 identical RoboTwin~2.0~\cite{chen2025robotwin2} trajectories) to derive the representation and corpus principles required for generalizable embodied mid-training.

\subsubsection{Action Representation Principles}

Comparing specialized single-platform formats against four executable Python variants on held-out RT-107 and general coding benchmark BigCodeBench-200~\cite{zhuo2025bigcodebench} (Table~\ref{tab:stage1_pareto}) yields three design principles:

\begin{enumerate}
\item \textbf{Boilerplate-free loop compaction hits the accuracy--latency Pareto frontier among Python formats.} Pure stepwise calls incur high turn overhead (10.84 turns), while dropping micro-action fallbacks collapses accuracy (29.9\%) and verbose Python wrappers double token volume. Folding free-space paths into standard \code{for} loops compresses visual round-trips to 5.05 turns while reaching the highest manipulation accuracy among Python formats (38.3\%).
\item \textbf{General code co-training mitigates action-only coding collapse.} Fine-tuning solely on narrow embodied scripts collapses BigCodeBench-200 from 45.0\% to 2.5\%, whereas mixing lightweight open-source Python replay recovers coding accuracy to 36.5\% without adding closed-loop latency.
\item \textbf{Standard Python synergizes with general code, whereas private DSLs interfere.} Under the identical Python replay, a custom DSL degrades on both manipulation (-4.7~pp) and general coding (-5.5~pp), whereas Loop-Compacted Python improves on both.
\end{enumerate}

\begin{table}[!ht]
\centering
\caption{Controlled action-representation probe fine-tuning Qwen3.8-27B on 4,000 matched RoboTwin~2.0 trajectories (2 epochs), evaluated on pure-RGB RT-107 and BigCodeBench-200.}
\label{tab:stage1_pareto}
\footnotesize
\setlength{\tabcolsep}{4.5pt}
\resizebox{\linewidth}{!}{%
\begin{tabular}{@{}l c c c c c c c c@{}}
\toprule
\textbf{Action Representation / Setting} & \textbf{RT-107 ($N{=}107$)} & \textbf{Seen ($N{=}33$)} & \textbf{Unseen ($N{=}74$)} & \textbf{Turns $N$} & \textbf{Tokens $G$} & $\mathbf{T_{@100}}$\textbf{(s)} & $\mathbf{T_{\mathrm{eff}}}$\textbf{(s)} & \textbf{BCB-200 ($N{=}200$)} \\
\midrule
Qwen3.8-27B (0-shot) & 0.0\% & 0.0\% & 0.0\% & --- & --- & --- & --- & \textbf{45.0\%} \\
One-Shot CaP Prompting~\cite{liang2023code} & 5.6\% & 18.2\% & 0.0\% & --- & --- & --- & --- & --- \\
\midrule
\multicolumn{9}{@{}l}{\textit{Single-Platform Specialized Format References}} \\
\addlinespace[2pt]
Mixed-Granularity DSL & 37.4\% & 57.6\% & 28.4\% & 7.95 & 461.4 & 4.61 & 12.56 & 39.0\% \\
Mixed-Granularity DSL + Code Replay & 32.7\% & 42.4\% & 28.4\% & 7.40 & 432.3 & 4.32 & 11.72 & 33.5\% \\
Mixed-Granularity DSL (w/o Fallbacks) & 29.9\% & 48.5\% & 21.6\% & 5.38 & 231.8 & 2.32 & 7.69 & 34.0\% \\
Pure Stepwise Primitives & \textbf{41.1\%} & 51.5\% & \textbf{36.5\%} & 10.84 & 644.6 & 6.45 & 17.29 & 40.0\% \\
\midrule
\multicolumn{9}{@{}l}{\textit{Executable Python Representations}} \\
\addlinespace[2pt]
Segmented Python & 34.6\% & 66.7\% & 20.3\% & 4.89 & 1,206.2 & 12.06 & 16.95 & 29.0\% \\
Segmented Python + Code Replay & 33.6\% & 60.6\% & 21.6\% & \textbf{4.83} & 1,190.8 & 11.91 & 16.74 & 34.5\% \\
Verbose Hybrid Python & 35.5\% & \textbf{69.7\%} & 20.3\% & 7.87 & 1,318.4 & 13.18 & 21.05 & \drop{3.5\%} \\
Compact Python (w/o Loops) + Code Replay & 35.5\% & 42.4\% & \textbf{32.4\%} & 6.92 & \textbf{504.1} & \textbf{5.04} & \textbf{11.96} & 34.5\% \\
Loop-Compacted Python & 36.4\% & 48.5\% & 31.1\% & 5.10 & 694.5 & 6.95 & 12.05 & \drop{2.5\%} \\
\hirow \starMark\textbf{Loop-Compacted Python + Code Replay} & \textbf{38.3\%} & 54.5\% & 31.1\% & 5.05 & 691.3 & 6.91 & \textbf{11.96} & \textbf{36.5\%} \\
\bottomrule
\end{tabular}%
}
\par\vspace{2pt}{\raggedright\footnotesize \textit{Note:} RT-107 comprises 33 seen-task novel-seed and 74 unseen-task episodes. Efficiency columns report means over successful episodes ($T_{@100}=G/100$, $T_{\mathrm{eff}}=T_{@100}+N\cdot\Delta$ at $\Delta=1.0~\text{s}$).\par}
\end{table}

\subsubsection{Cross-Morphology Physical Bottlenecks}
\label{sec:contact_bottleneck}

Testing narrow fine-tuned policies zero-shot on unseen single-arm LIBERO-120~\cite{liu2023libero} and dual-arm RoboDojo-87~\cite{chen2026robodojo} separates interface syntax from cross-embodiment execution (Table~\ref{tab:contact_cliff}). Although the unified Python grammar and \code{[EmbodimentSpec]} header achieve 96.74\%--100.00\% action validity, task success remains 0.0\% on both suites. On LIBERO-120, the arm stalls at a median 19.4~cm height offset above targets without closing the gripper, while on RoboDojo-87, the arms displace objects in 65.5\% of episodes yet complete zero stable grasps or corrective re-grasps. Narrow single-platform fine-tuning thus transfers code syntax without cross-morphology spatial calibration, grasp completion, or online recovery.

\begin{table}[!ht]
\centering
\caption{Zero-shot cross-morphology transfer of the Table~\ref{tab:stage1_pareto} RoboTwin-trained Loop-Compacted Python policy onto unseen single-arm (LIBERO-120) and dual-arm (RoboDojo-87) platforms.}
\label{tab:contact_cliff}
\footnotesize
\setlength{\tabcolsep}{4.5pt}
\begin{tabularx}{\linewidth}{@{}l c c Y@{}}
\toprule
\textbf{Unseen Target Morphology \& Suite} & \textbf{0-Shot Success} & \textbf{Action Validity} & \textbf{Physical Interaction Behavior} \\
\midrule
LIBERO-120~\cite{liu2023libero} (1-arm, $N{=}120$) & \drop{0.0\%} & \textbf{100.00\%} & End-effector hovers above targets (median offset $\Delta z = 19.4~\text{cm}$); gripper-closure rate 0.0\% (expert reference 82.5\%). \\
\addlinespace[3pt]
RoboDojo-87~\cite{chen2026robodojo} (2-arm, 29 tasks $\times$ 3 layouts, $N{=}87$) & \drop{0.0\%} & \textbf{96.74\%} & \textbf{65.5\%} of episodes displace targets by $>3~\text{cm}$ (covering 82.8\% of tasks), yet grasp completion is 0.0\%. \\
\bottomrule
\end{tabularx}
\end{table}

\section{Multi-Embodiment Four-Pillar Data Engine}
\label{sec:data}

\subsection{Four-Pillar Corpus Composition}
\label{sec:corpus_comp}

Our four-pillar corpus design combines the controlled representation ablation in Section~\ref{sec:prestudy} with the cross-morphology behavioral observations above. While Table~\ref{tab:stage1_pareto} directly establishes boilerplate-free loop-compacted Python co-trained with \textbf{General and Agentic Code (\texttt{C})} to mitigate action-only coding collapse, the zero-shot failures on RoboDojo-87 and LIBERO-120 in Table~\ref{tab:contact_cliff} motivate three complementary supervision sources. First, scaling demonstrations across diverse morphologies (\textbf{Embodied Execution, \texttt{E}}) supplies multi-platform 3D approach and grasping trajectories beyond a single workspace. Second, incorporating authentic online error-diagnosis and recovery traces (\textbf{Closed-Loop Reflection, \texttt{R}}) targets corrective re-grasping when contacts slip or displace objects. Third, because policies trained on narrow robot views struggle under unfamiliar camera perspectives and risk narrowing visual representations toward synthetic simulator frames, we co-train \textbf{Spatial and Visual Understanding (\texttt{U})} (covering multi-view geometry, 3D bounding boxes, 2D contact affordances, and general visual QA) to provide camera-diverse spatial cues while preserving broad multimodal perception (evaluated in Section~\ref{sec:native_vlm_code}).

We instantiate all four pillars entirely from public open-source datasets, starting from an $\sim$\textbf{80B-token} raw pool ($>6.4$~TiB across 19.1M records). Because general code and static visual QA vastly outnumber verified robot trajectories in public repositories, training on the full $>41.7$B purified reserve would dilute embodied control signals, whereas aggressive oversampling would induce template memorization. Under a global copy cap ($\le 4$), we stratify a balanced \textbf{4.45B} mid-training corpus spanning \textbf{50 robot embodiments} across Pillars~\texttt{E} and~\texttt{R} (Table~\ref{tab:corpus}).

\begin{table}[!ht]
\centering
\caption{Composition, scale, and design roles of the 4.45B four-pillar mid-training corpus distilled from an $\sim$80B open-source pool across 50 robot embodiments.}
\label{tab:corpus}
\footnotesize
\setlength{\tabcolsep}{4.5pt}
\begin{tabularx}{\linewidth}{@{}l Y c c L{0.22\linewidth}@{}}
\toprule
\textbf{Corpus Pillar} & \textbf{Data Scope} & \thead{\textbf{Raw Pool}\\\textbf{Tokens}} & \thead{\textbf{Mid-Train}\\\textbf{Tokens (Share)}} & \textbf{Design Role} \\
\midrule
\textbf{\texttt{E} $\cdot$ Embodied} & 142.6k multi-view loop-compacted Python episodes across 39 embodiments (2-arm: 39.9\% episodes, 63.2\% tokens) & 28.4--33.2B+ & \textbf{1,095.1M (24.61\%)} & Cross-embodiment contact \& kinematic supervision \\
\addlinespace[1.5pt]
\textbf{\texttt{R} $\cdot$ Reflection} & 50-embodiment online failure diagnosis, progress checks, and recovery traces (129.4k) & $\sim$2.42B+ & \textbf{322.2M (7.24\%)} & Online error recognition \& recovery priors \\
\addlinespace[1.5pt]
\textbf{\texttt{U} $\cdot$ Spatial \& Visual} & 3D boxes, contact affordances, multi-view geometry, referring, and visual QA (1.60M) & $\sim$11.0B+ & \textbf{1,464.5M (32.91\%)} & Spatial \& general visual perception \\
\addlinespace[1.5pt]
\textbf{\texttt{C} $\cdot$ General Code} & Python/agentic reasoning, multi-turn repo engineering, and 3D CAD code (39.6k) & 37.20B & \textbf{1,568.2M (35.24\%)} & Control-flow regularization \& syntax stability \\
\midrule
\hirow \starMark\textbf{Four-Pillar Total} & \textbf{50 embodiments ($>41.7$B clean reserve; copy cap $\le 4$)} & \textbf{79.0--83.8B+} & \textbf{4,450.0M (4.45B)} & \textbf{\texttt{E+R} 31.85\% / \texttt{U+C} 68.15\%} \\
\bottomrule
\end{tabularx}
\end{table}

\subsection{Inductive-Bias Curation and Cross-Embodiment Balancing}
\label{sec:hygiene}

\begin{figure}[!t]
\centering
\includegraphics[width=\linewidth]{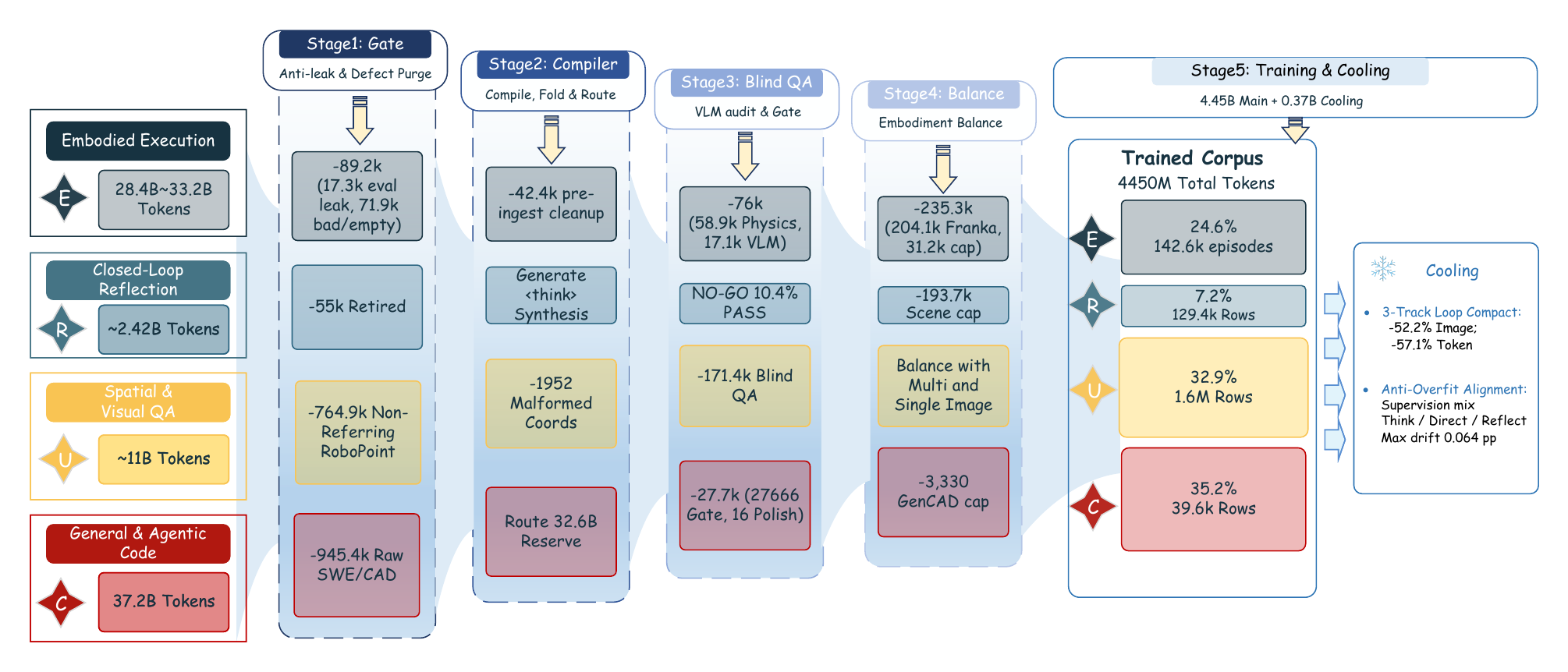}
\caption{\textbf{Five-stage four-pillar data curation pipeline.} Negative counts denote records pruned at Stages~1--4 across Pillars~\texttt{E/R/U/C} (decontamination, loop and causal \code{<think>} compilation, dual-gate kinematic and VLM blind audit, and morphology rebalancing), yielding the 4.45B main mid-training corpus and 0.37B zero-repeat cosine annealing (\code{Cooling}) set (Stage~5).}
\label{fig:data_pipeline}
\end{figure}

Raw open-source robot trajectories, spatial QA datasets, and code repositories cannot be co-trained naively. Benchmark overlaps inflate downstream scores, uncalibrated wrist rotations and hindsight rationalizations corrupt closed-loop causality, and heavy Franka concentration induces single-platform overfitting. As shown in Figure~\ref{fig:data_pipeline}, our five-stage pipeline transforms noisy public logs into verifiable physical and programmatic priors (per-stage filtering counts appear in Appendix~\ref{app:pipeline_detail}, Table~\ref{tab:app_pipeline_spec}).

\paragraph{Decontamination and Signal Admission (Stage 1)}
To prevent benchmark contamination and strip ungrounded noise early, Stage~1 enforces a dual-layer task and trajectory blacklist across all manipulation benchmarks (RT-107, bimanual simulation suites, and the LIBERO family), downstream SFT sets, and public multimodal evaluations. Concurrently, corrupted or zero-motion robot logs, legacy non-Python reflection formats, ungrounded spatial point dumps~\cite{yuan2024robopoint}, and malformed raw code scrapes are rejected before entering compilation and physical verification.

\paragraph{Canonical Kinematic and Causal Compilation (Stage 2)}
To unify incompatible hardware conventions, multi-source trajectories are mapped into canonical base- or world-relative coordinate frames with end-effector Euler angles normalized to $(-180^\circ, 180^\circ]$ and compiled into boilerplate-free loop-compacted Python, while clean general code reserves are routed for stratified co-training. Crucially, to prevent hindsight shortcuts on reasoning-annotated trajectories in Pillars~\texttt{E} and~\texttt{R}, all future ground-truth states are stripped before synthesizing \code{<think>} chains grounded strictly in current visual observations and simulator feedback (generated via GPT-6.1 Terra and spot-checked with GPT-6.3 Astra).

\paragraph{Dual-Gate Physical and Visual Verification (Stage 3)}
Syntactic validity alone does not guarantee physical plausibility. Stage~3 pairs deterministic kinematic rules with an independent multimodal VLM blind audit. Per-arm $SO(3)$ geodesic step rotations above $95^\circ$, out-of-bound gripper widths, and code records failing AST or credential checks are rejected deterministically, while the VLM blind audit removes visually inconsistent trajectories and noisy spatial-visual QA pairs. Notably, candidate public reflection datasets built via offline trajectory perturbation or post-hoc trajectory rewriting achieve only a 10.4\% blind-audit pass rate and are blocked at the source level, ensuring Pillar~\texttt{R} is grounded in authentic online failure-and-recovery rollouts rather than offline trajectory perturbations.

\paragraph{Cross-Embodiment and Scene Rebalancing (Stage 4)}
Public manipulation pools are heavily skewed toward tabletop Franka setups ($>70\%$ of raw trajectories), which encourages policies to memorize a fixed workspace geometry rather than condition on \code{[EmbodimentSpec]}. Stage~4 applies morphology, scene, and single-source quota caps under the global copy cap ($\le 4$), reducing Franka-family representation to 19.0\% of Pillar~\texttt{E} tokens while preserving long-tail bimanual, mobile, and humanoid platforms across all 50 embodiments~\cite{oxe2024openx,khazatsky2024droid,walke2023bridgedata,zhao2023aloha,bu2025agibot} (Appendix~\ref{app:pipeline_detail}, Table~\ref{tab:app_embodiments}), alongside balanced single- versus multi-view spatial QA and 3D CAD geometry~\cite{alam2024gencad}.

\paragraph{Length-Stratified Interleaved Packing (Stage 5)}
Finally, to prevent gradient oscillation across heterogeneous sequence lengths and modalities, the purified four-pillar pool is stratified by exact token length into the 4.45B main mid-training corpus across 20 sequential balanced slices, keeping pillar and morphology ratios uniform throughout training while extracting the zero-repeat annealing subset detailed below.

\subsection{Cosine Annealing Corpus Refinement}
\label{sec:loop_compact}

While the 4.45B main mid-training corpus uses boilerplate-free loop-compacted Python, it permits up to $4\times$ resampling under a higher peak learning rate. To mitigate late-stage overfitting to resampled action templates, we curate a single \textbf{0.37B zero-repeat cosine annealing corpus} (299,141 unique samples, strict copy cap of 1 across all 50 embodiments). The corpus is partitioned into 10 sequential training slices so that thinking, direct-output, and reflection supervision shares stay uniform throughout cosine learning-rate decay (maximum inter-slice drift of 0.064~pp).

Compared with general loop compilation in main mid-training, annealing applies finer \textbf{Three-Track Fidelity-Preserving Loop Compaction} tailored to trajectory motion structure. First, the \textbf{Full Loop-Compaction Track} folds smooth free-space motions into \code{lerp}/\code{bezier}/\code{waypoints} loops and merges synchronized dual-arm \code{move\_both} calls and standalone gripper turns. Relative to raw stepwise traces, this track compresses frames and turns by 52.2\% and tokens by 57.1\% while preserving millimeter-level kinematic fidelity and exact gripper-event ordering. Second, the \textbf{Breakpoint-Preserving Light-Compaction Track} retains critical visual feedback nodes (grasp/release transitions, contact reversals, and occlusion shifts) on multi-stage and recovery trajectories. Third, the \textbf{Native Compact-Script Track} keeps concise native scripts on short-horizon precision tasks to support low-latency direct output. All annealed trajectories pass 100\% AST syntax parsing and kinematic bound checks, with sampled offline simulator replay achieving 100.0\% pass rate on LIBERO and 88.9\% on bimanual suites (Appendix~\ref{app:pipeline_detail}, Table~\ref{tab:app_pipeline_spec}).

\section{Mid-Training and Annealing Recipe}
\label{sec:recipe}

\subsection{Long-Context Joint Training}

Multi-turn manipulation episodes with multi-view camera histories and multi-file code repositories vary by more than two orders of magnitude in token length, making fixed-length padding wasteful and short-context truncation destructive to long-horizon state tracking. Starting from Qwen3.8-27B, we pack interleaved four-pillar records up to a 128k (131,072-token) context window without padding, enforcing cross-document attention isolation masks so visual frames and variable namespaces never leak across packed episodes. Supervision loss is restricted to assistant \code{<think>} and code outputs, masking system prompts, visual tokens, and simulator receipts so gradients concentrate on decision-making rather than prompt reconstruction. To preserve broad pre-trained visual representations while adapting cross-modal grounding and multi-line Python emission, we keep the vision encoder frozen across both stages and jointly update the vision-language projector, language backbone, and native multi-token prediction auxiliary head (MTP-1, loss weight $0.1$)~\cite{gloeckle2024mtp}, which supplies lookahead supervision over structured code tokens.

\subsection{Dual-Mode Reasoning Supervision}
\label{sec:dual_thinking}

To train a single set of weights for the switchable dual-mode interface~\cite{yang2025qwen3} defined in Section~\ref{sec:interface}, we apply the turn-level state-aware thinking dropout schedule shown in Figure~\ref{fig:arch} (Panel~2). On reasoning-annotated trajectories in Pillars~\texttt{E/R}, initial global-planning turns, runtime error-recovery turns, and closed-loop reflection turns retain \code{<think>} chains at 100\%, whereas routine intermediate turns retain 85\% and drop 15\% with mode conditioning switched to \code{[Thinking: off]}. Reasoning-annotated agentic coding turns in Pillar~\texttt{C} retain 80\% and drop 20\% to \code{[Thinking: off]} (with static repository code defaulting to \code{off}), while Spatial and Visual Understanding samples in Pillar~\texttt{U} use direct-answer supervision without \code{<think>} blocks.

\subsection{Training Convergence and Cosine Annealing}

\begin{table}[!ht]
\centering
\caption{Optimization schedule and loss convergence across main mid-training and zero-repeat cosine annealing (initialized from Qwen3.8-27B at 128k context, 2.36M tokens/step).}
\label{tab:midtrain_dynamics}
\footnotesize
\setlength{\tabcolsep}{4.5pt}
\begin{tabularx}{\linewidth}{@{}Y c c c c c@{}}
\toprule
\textbf{Training Phase} & \textbf{Tokens / Steps} & \thead{\textbf{Cosine LR}\\\textbf{(Peak $\rightarrow$ End)}} & \thead{\textbf{LM Loss}\\\textbf{(First 5 $\rightarrow$ Last 20)}} & \thead{\textbf{MTP-1 Loss}\\\textbf{(Start $\rightarrow$ End)}} & \textbf{Steady Grad Norm} \\
\midrule
\hirow \starMark\textbf{MidRobo Main Mid-Training} & \textbf{4.45B / 1,895} & $5.0\text{e-}5 \rightarrow 1.0\text{e-}6$ & \textbf{0.6466 $\rightarrow$ 0.3341} & \textbf{1.1776 $\rightarrow$ 0.2704} & \textbf{0.20--0.23} \\
\hirow \starMark\textbf{MidRobo Cosine Annealing} & \textbf{0.37B$^\dagger$ / 150} & $1.5\text{e-}5 \rightarrow 1.0\text{e-}6$ & \textbf{0.5661 $\rightarrow$ 0.4147} & \textbf{0.6128 $\rightarrow$ 0.4745} & \textbf{0.18--0.20} \\
\bottomrule
\multicolumn{6}{@{}p{0.985\linewidth}@{}} {\footnotesize \textit{Shared setup:} 18 packed 131,072-token sequences/step, AdamW ($\beta_1{=}0.9$, $\beta_2{=}0.95$, weight decay $0.01$, grad clip $1.0$, 3\% linear warmup), bf16 mixed precision (fp32 master weights), frozen ViT. $^\dagger$150 steps consume 0.35B (353.9M) packed tokens without replacement from the 0.37B (371.0M) zero-repeat pool.}
\end{tabularx}
\end{table}

Main mid-training first builds broad cross-morphology kinematic, reflection, spatial, and coding priors over the 4.45B corpus under a full-scale cosine schedule, where bounded resampling ($\le 4\times$) exposes long-tail robot platforms without starving embodied tokens. Because high-learning-rate resampling can bias direct output toward frequent trajectory templates late in training, we follow main mid-training with a zero-repeat cosine annealing stage~\cite{hu2024minicpm} on the 0.37B three-track corpus, resetting optimizer states and stepping peak learning rate down to 30\% of the main phase (Table~\ref{tab:midtrain_dynamics}, with loss curves in Section~\ref{sec:sft}, Figure~\ref{fig:sft}a). Across both stages, language-modeling and MTP-1 auxiliary losses converge smoothly without gradient spikes, internalizing conditional branching into the direct-output pathway (Section~\ref{sec:dual_mode_eval} and Appendix~\ref{app:cooling_dual_mode}) to yield the unified MidRobo backbone evaluated throughout Section~\ref{sec:eval}.

\section{Experiments}
\label{sec:eval}

We evaluate MidRobo across five progressive settings covering zero-fine-tuning cross-embodiment manipulation (Section~\ref{sec:zeroshot_control}), downstream RGB-D code supervised fine-tuning (Section~\ref{sec:sft}), dual-mode reasoning across zero-fine-tuning and post-SFT stages (Section~\ref{sec:dual_mode_eval}), pure-RGB online reinforcement learning and 11-axis out-of-distribution generalization (Section~\ref{sec:pure_rgb}), and spatial grounding and general multimodal retention across 19 public benchmarks (Section~\ref{sec:native_vlm_code}). Across all manipulation settings, MidRobo initializes from the single cosine-annealed checkpoint and is compared head-to-head against Qwen3.8-27B under matched data, hyperparameters, and evaluation protocols.

\subsection{Zero-Fine-Tuning Cross-Embodiment Manipulation}
\label{sec:zeroshot_control}

We first test whether embodied mid-training alone instills directly executable manipulation priors across robot morphologies before any task-specific post-training begins. Without downstream fine-tuning, we evaluate MidRobo and Qwen3.8-27B in the RGB-D coordinate mode of Section~\ref{sec:interface} across held-out single-arm LIBERO-2000~\cite{liu2023libero}, domain-randomized bimanual RoboTwin-250~\cite{chen2025robotwin2}, and held-out dual-arm RoboDojo-328~\cite{chen2026robodojo} (\code{general\_pickup} and \code{align\_blocks} variants following PEAR~\cite{tang2026pear}), using an identical closed-loop Python executor~\cite{guo2026fastrua} with pre-built skill libraries disabled and default direct output (\code{[Thinking: off]}).

\paragraph{Coordinates Alone Do Not Yield Physical Control}
Even when RGB-D perception supplies explicit 3D object coordinates in the prompt, Qwen3.8-27B rarely completes single-arm tasks and struggles across dual-arm suites (Table~\ref{tab:zeroshot_embodied}). Inspection of baseline rollouts shows that without kinematic approach sequencing, wrist orientation alignment, or contact-guarded gripper timing, raw target coordinates routinely result in missed grasps and premature termination calls. Under the identical direct-output protocol, MidRobo achieves substantial out-of-the-box closed-loop manipulation across all three benchmarks prior to any task-specific adaptation.

\begin{table}[!ht]
\centering
\caption{Zero-fine-tuning closed-loop manipulation success rates (\%) across single- and dual-arm suites in RGB-D coordinate mode ($N{=}2{,}578$, \code{[Thinking: off]}, $T{=}0.0$, 60-turn episode cap).}
\label{tab:zeroshot_embodied}
\footnotesize
\setlength{\tabcolsep}{5pt}
\begin{tabularx}{\linewidth}{@{}Y c c c@{}}
\toprule
\textbf{Benchmark (Episodes / Morphology)} & \textbf{Qwen3.8-27B} & \textbf{MidRobo} & \textbf{$\Delta$ vs.\ Qwen3.8-27B} \\
\midrule
\textbf{LIBERO-2000} (Held-out 1-arm suite, $N{=}2{,}000$) & 4.00\% & \textbf{67.35\%} & \gain{+63.35~pp} \\
\subrow Held-out Val-400 (seeds 40--49, $N{=}400$) & 4.25\% & \textbf{67.25\%} & \gain{+63.00~pp} \\
\subrow Long-horizon LIBERO-10 ($N{=}500$) & 4.40\% & \textbf{57.80\%} & \gain{+53.40~pp} \\
\subrow Object / Goal / Spatial ($N{=}500$ each) & 7.2 / 4.4 / 0.0\% & \textbf{90.8 / 64.2 / 56.6\%} & \gain{+83.6 / +59.8 / +56.6~pp} \\
\textbf{RoboTwin-250} (Randomized 2-arm, $N{=}250$) & 21.60\% & \textbf{44.00\%} & \gain{+22.40~pp} \\
\textbf{RoboDojo-328} (Held-out 2-arm suite, $N{=}328$) & 13.72\% & \textbf{27.44\%} & \gain{+13.72~pp} \\
\midrule
\hirow \starMark\textbf{Three-Benchmark Macro Average} & 13.11\% & \textbf{46.26\%} & \gain{+33.15~pp} \\
\hirow \starMark\textbf{Three-Benchmark Micro Average ($N{=}2{,}578$)} & 6.94\% & \textbf{60.01\%} & \gain{+53.07~pp} \\
\bottomrule
\end{tabularx}
\end{table}

\paragraph{Cross-Morphology Generalization}
Whereas narrow single-platform fine-tuning collapses completely on unseen morphologies despite valid Python syntax (Section~\ref{sec:contact_bottleneck}, Table~\ref{tab:contact_cliff}), four-pillar mid-training transfers directly across both single-arm tabletop manipulation (including multi-stage compositions in LIBERO-10) and bimanual workspaces, roughly doubling baseline success across both dual-arm benchmarks (unseen dual-arm whiteboard execution appears in Appendix~\ref{app:whiteboard}).

\subsection{Downstream Supervised Fine-Tuning}
\label{sec:sft}

A key test for a mid-trained backbone is whether its priors remain additive under strong in-domain supervised fine-tuning, rather than being washed out once target-environment demonstrations and depth-derived 3D coordinates are supplied. Following the Fast-RUA supervised fine-tuning configuration~\cite{guo2026fastrua}, we fine-tune both MidRobo and Qwen3.8-27B under an identical multi-source RGB-D code SFT recipe that combines manipulation trajectories from RoboDojo~\cite{chen2026robodojo}, LIBERO-PRO~\cite{zhou2025liberopro}, RoboCasa~\cite{nasiriany2024robocasa}, and RoboTwin~2.0~\cite{chen2025robotwin2} with general visual QA under the evaluation protocol of Section~\ref{sec:zeroshot_control}.

\begin{table}[!t]
\centering
\caption{Closed-loop manipulation success rates (\%) after matched multi-source RGB-D code SFT (default \code{[Thinking: off]}, $T{=}0.0$; RoboDojo-42 reports continuous stage progress / full-episode success).}
\label{tab:fastrua}
\footnotesize
\setlength{\tabcolsep}{5pt}
\begin{tabularx}{\linewidth}{@{}Y c c c@{}}
\toprule
\textbf{Benchmark (Episodes)} & \textbf{Qwen3.8-27B + SFT} & \textbf{MidRobo + SFT} & \textbf{$\Delta$ vs.\ Qwen3.8-27B + SFT} \\
\midrule
\textbf{LIBERO-2000} (40 tasks $\times$ 50 seeds, $N{=}2{,}000$) & 78.70\% & \textbf{80.20\%} & \gain{+1.50~pp} \\
\subrow Held-out Val-400 (seeds 40--49, $N{=}400$) & 78.25\% & \textbf{81.00\%} & \gain{+2.75~pp} \\
\subrow Object / Goal / 10 / Spatial ($N{=}500$ each) & 89.2 / 79.6 / 64.0 / \textbf{82.0\%} & \textbf{94.4 / 84.2 / 65.8} / 76.4\% & +5.2 / +4.6 / +1.8 / -5.6~pp \\
\textbf{RoboTwin-250} (50 bimanual tasks, $N{=}250$) & 44.00\% & \textbf{53.20\%} & \gain{+9.20~pp} \\
\textbf{RoboDojo-328} (Pickup + Align, $N{=}328$) & 61.28\% & \textbf{65.85\%} & \gain{+4.57~pp} \\
\midrule
\hirow \textbf{Three-Benchmark Macro Average} & 61.33\% & \textbf{66.42\%} & \gain{+5.09~pp} \\
\hirow \textbf{Three-Benchmark Micro Average ($N{=}2{,}578$)} & 73.12\% & \textbf{75.76\%} & \gain{+2.64~pp} \\
\midrule
\textbf{RoboDojo-42} (42 official tasks, $N{=}42$, Progress / Success) & 17.50 / 16.67\% & \textbf{19.64} / 16.67\% & \gain{+2.14} / +0.00~pp \\
\midrule
\hirow \starMark\textbf{Dynamic-Hybrid Reasoning (Section~\ref{sec:dual_mode_eval})}$^\dagger$ & 64.98 / 73.78\% & \textbf{67.07 / 77.85\%} & \gain{+2.09 / +4.07~pp} \\
\bottomrule
\multicolumn{4}{@{}p{0.985\linewidth}@{}} {\footnotesize \textit{SFT setup:} 1:1 manipulation-to-VQA mix, 2 epochs (2,828 steps), cosine LR $10^{-5}$, global batch size 48. $^\dagger$Matched Macro / Micro accuracy under on-demand reasoning (Section~\ref{sec:dual_mode_eval}).}
\end{tabularx}
\end{table}

\begin{figure}[!t]
\centering
\includegraphics[width=0.98\linewidth]{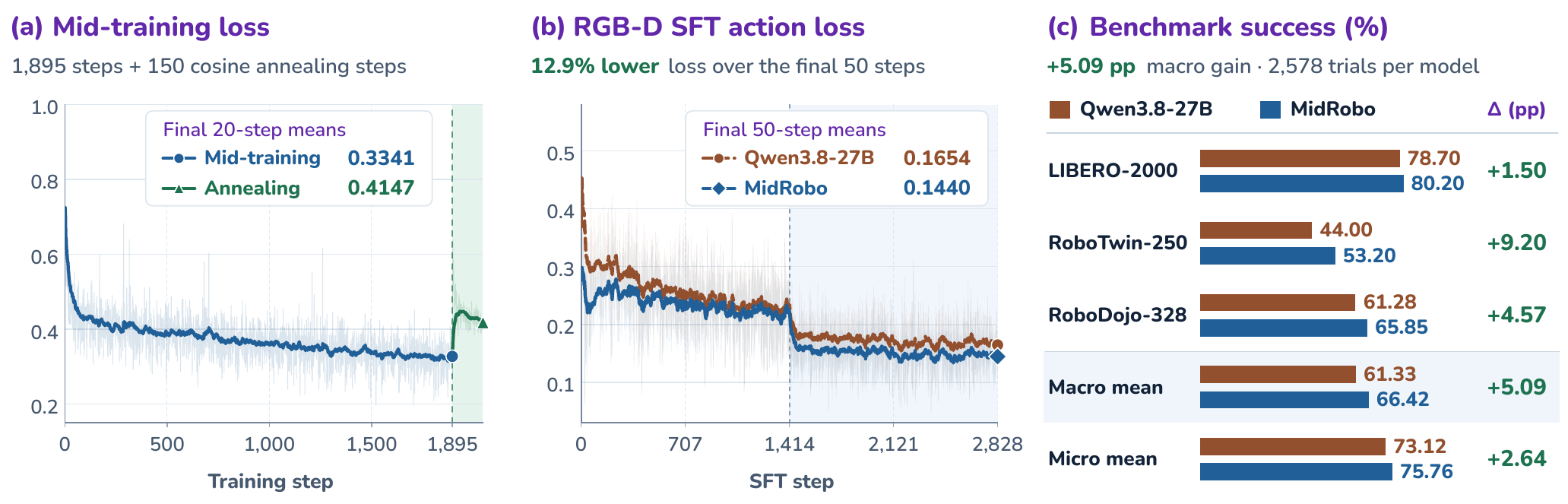}
\caption{\textbf{Mid-training and downstream RGB-D code SFT results.} (a)~Main mid-training and cosine annealing LM loss. (b)~Downstream SFT action-prediction loss comparing MidRobo against Qwen3.8-27B over 2,828 steps. (c)~Post-SFT closed-loop success rates across the three primary manipulation suites ($N{=}2{,}578$).}
\label{fig:sft}
\end{figure}

\paragraph{Accelerated Convergence and Additive Gains}
Initializing from MidRobo lowers action-prediction loss from the first update and preserves a consistent optimization margin throughout fine-tuning (Figure~\ref{fig:sft}b), translating into higher overall closed-loop accuracy across the three manipulation suites (Table~\ref{tab:fastrua}, Figure~\ref{fig:sft}c). Mid-training priors thus complement rather than duplicate in-domain imitation supervision.

\paragraph{Scaling with Task and Articulation Diversity}
Gains scale with benchmark diversity and contact complexity. Where in-domain RGB-D demonstrations already bring the baseline to a high level on single-arm LIBERO-2000, MidRobo delivers its largest improvements on dual-arm RoboDojo-328 and domain-randomized 50-task RoboTwin-250, cutting the share of zero-score RoboTwin tasks in half (30.0\% to 14.0\%) and unlocking previously unsolved articulated tasks such as \code{turn\_switch} and \code{open\_microwave} (Appendix~\ref{app:sft_breakdown}, Table~\ref{tab:sft_task_breakdown}). On ultra-long-horizon RoboDojo-42~\cite{chen2026robodojo}, compounding multi-stage errors still cap full-episode completion for both policies, though MidRobo advances further along intermediate task stages.

\subsection{Dual-Mode Reasoning Evolution Across Mid-Training and SFT}
\label{sec:dual_mode_eval}

Whereas test-time reasoning steadily benefits static math and coding benchmarks, it remains unclear when an embodied agent should deliberate in language versus execute action code directly inside a physical closed loop. Reusing the exact checkpoints from Sections~\ref{sec:zeroshot_control} and~\ref{sec:sft} without extra parameters, we compare default direct output (\code{[Thinking: off]}) against two inference-time overlays across all 2,578 RGB-D episodes (Table~\ref{tab:dual_mode_2578}). The \textbf{+~Always-ON} regime forces \code{<think>...</think>} deliberation on every turn. By contrast, \textbf{+~Dynamic-Hybrid} mirrors Section~\ref{sec:dual_thinking} via state-triggered switching that enables \code{[Thinking: on]} on initial global planning (Turn~0), defaults to direct output across routine motions, and re-enables \code{[Thinking: on]} only when the JSON state receipt reports a runtime error, failed grasp, or stall.

\begin{table}[!t]
\centering
\caption{Dual-mode reasoning accuracy, activation share, and output efficiency comparing default direct output (\code{[Thinking: off]}) against \code{+ Dynamic-Hybrid} and \code{+ Always-ON} regimes before and after RGB-D code SFT ($N{=}2{,}578$, $T{=}0.0$).}
\label{tab:dual_mode_2578}
\footnotesize
\renewcommand{\arraystretch}{1.08}
\setlength{\tabcolsep}{4.5pt}
\resizebox{\linewidth}{!}{%
\begin{tabular}{@{}l c c c c c c c c@{}}
\toprule
\textbf{Model \& Reasoning Regime ($N{=}2{,}578$)} & \textbf{LIBERO-2000} & \textbf{RT-250} & \textbf{RD-328} & \textbf{Macro / Micro} & \textbf{Think\%} & \textbf{Turns} & \textbf{Tokens / Ep} & \textbf{Early-Finish} \\
\midrule
\multicolumn{9}{@{}l}{\textit{(I) Zero-Fine-Tuning Initialization}} \\
\addlinespace[1.5pt]
Qwen3.8-27B & 4.00\% & 21.60\% & 13.72\% & 13.11 / 6.94\% & 0.0\% & 26.8 & 3,617 & \drop{648} \\
\subrow + Dynamic-Hybrid & 9.45\% & 26.00\% & 15.85\% & 17.10 / 11.87\% & 22.8\% & 24.0 & 14,473 & \drop{705} \\
\subrow + Always-ON & 21.00\% & 33.60\% & 15.24\% & 23.28 / 21.49\% & 100.0\% & 17.0 & \drop{45,908} & 331 \\
\addlinespace[2pt]
\hirow \starMark\textbf{MidRobo} & \textbf{67.35\%} & 44.00\% & \textbf{27.44\%} & \textbf{46.26 / 60.01\%} & 0.0\% & 12.9 & \textbf{1,690} & \textbf{72} \\
\subrow + Dynamic-Hybrid & 64.75\% & 40.00\% & 24.70\% & 43.15 / 57.25\% & 28.7\% & 12.4 & 1,919 & 133 \\
\subrow + Always-ON & 63.75\% & \textbf{44.40\%} & 16.46\% & 41.54 / 55.86\% & 100.0\% & \textbf{11.3} & 2,001 & \drop{223} \\
\midrule
\multicolumn{9}{@{}l}{\textit{(II) Downstream RGB-D Code Supervised Fine-Tuning (2,828 Steps)}} \\
\addlinespace[1.5pt]
Qwen3.8-27B + SFT & 78.70\% & 44.00\% & 61.28\% & 61.33 / 73.12\% & 0.0\% & 11.8 & 1,321 & 15 \\
\subrow + Dynamic-Hybrid & 77.90\% & 51.20\% & \textbf{65.85\%} & 64.98 / 73.78\% & 28.1\% & 11.5 & 2,234 & 41 \\
\subrow + Always-ON & 74.30\% & 49.20\% & 48.48\% & 57.33 / 68.58\% & 100.0\% & 11.3 & 4,153 & \drop{186} \\
\addlinespace[2pt]
MidRobo + SFT & 80.20\% & 53.20\% & \textbf{65.85\%} & 66.42 / 75.76\% & 0.0\% & 11.3 & \textbf{1,282} & \textbf{14} \\
\hirow \starMark\textbf{+ Dynamic-Hybrid} & \textbf{83.10\%} & \textbf{54.40\%} & 63.72\% & \textbf{67.07 / 77.85\%} & 26.6\% & 10.8 & 1,692 & 27 \\
\subrow + Always-ON & 78.85\% & \textbf{54.40\%} & 46.04\% & 59.76 / 72.30\% & 100.0\% & \textbf{10.4} & 2,913 & \drop{133} \\
\bottomrule
\end{tabular}%
}
\par\vspace{2pt}{\raggedright\footnotesize \textit{Note:} Unindented model rows use default direct output (\code{[Thinking: off]}). RT-250 and RD-328 denote RoboTwin-250 and RoboDojo-328. Think\% is turn-weighted, Turns and Tokens/Ep report micro-averages over $N{=}2{,}578$ episodes, and Early-Finish sums premature episode-termination calls across the three suites.\par}
\end{table}

\paragraph{Cold-Start Improvisation vs.\ Embodied Direct Execution}
Without mid-trained physical priors, the un-adapted Qwen3.8-27B base model cannot reliably map 3D coordinates into executable manipulation sequences under direct output. Enabling explicit \code{<think>} chains lets the base model partially compensate for this cold-start gap by verbally deriving coordinate offsets and task subgoals from scratch on each step, yet improvising spatial kinematics through natural language alone proves heavily strained (Table~\ref{tab:dual_mode_2578}). Because verbal reasoning lacks grounded physical calibration for approach clearance, wrist alignment, and grasp closure timing, the base model expends massive multi-page deliberations on every turn while still stalling far below zero-fine-tuning MidRobo's direct-output pathway. Conversely, once a policy possesses embodied control priors through mid-training or downstream SFT, forcing \code{<think>} on every routine turn shifts from a costly cold-start crutch to active interference, degrading closed-loop accuracy across both MidRobo stages and Qwen3.8-27B + SFT by inflating output volume, disrupting fine contact alignment, and multiplying premature episode-termination calls (Early-Finish).

\paragraph{Complementary Roles of Annealing and Downstream SFT}
Prior to post-training, MidRobo's direct-output pathway already cuts mean interaction turns, token cost, and premature terminations dramatically relative to the base model (Table~\ref{tab:dual_mode_2578}), reflecting loop and branching internalization across mid-training and cosine annealing. Invoking zero-shot \code{<think>} on uncalibrated downstream scene receipts, however, triggers overly aggressive stopping and leaves Dynamic-Hybrid slightly below direct output before SFT. Standard downstream code SFT requires no dual-mode RL. By calibrating target-environment perception and stopping boundaries, it suppresses premature finishes across modes and unlocks the mid-trained reasoning prior.

\paragraph{Mid-Training Equips Concise, Well-Calibrated On-Demand Reasoning}
Comparing both fine-tuned policies under Dynamic-Hybrid shows how mid-training equips the policy for concise, well-calibrated on-demand reasoning (Table~\ref{tab:dual_mode_2578}). Without mid-training, switching Qwen3.8-27B + SFT from direct output to Dynamic-Hybrid lifts dual-arm retry rates and macro accuracy, yet introduces single-arm premature-finish regressions on LIBERO-2000 alongside substantial token expansion. By contrast, activating reasoning selectively on initial planning and error or stall receipts brings MidRobo + SFT to our strongest overall performance across both macro and micro averages without single-arm regression, while remaining markedly more token-efficient and generating fewer premature stops than the hybrid baseline. Gains concentrate on spatial disambiguation and multi-stage planning, whereas pure geometric contact alignment continues to favor direct visuomotor code.

\subsection{Online Reinforcement Learning and Out-of-Distribution Generalization}
\label{sec:pure_rgb}

Moving from depth-equipped imitation to depth-free online reinforcement learning, we examine how mid-training shapes cold-start exploration, multi-turn visual verification, and out-of-distribution generalization where sparse or length-shaped rewards readily induce open-loop shortcuts. Operating in the pure-RGB visual-anchoring mode of Section~\ref{sec:interface} without depth sensors or external 3D detectors, we follow PEAR~\cite{tang2026pear} to run a matched 120-step single-environment GRPO~\cite{shao2024deepseekmath} ablation with explicit reasoning enabled (\code{[Thinking: on]} during both $T{=}1.0$ rollouts and $T{=}0.2$ evaluation) under length-shaped success reward $1 + 5000/L_{\mathrm{tok}}$ (where $L_{\mathrm{tok}}$ counts total episode output tokens across \code{<think>} and Python action blocks, so online GRPO directly optimizes and compresses visual-anchoring \code{<think>} chains end to end) across a two-phase LIBERO curriculum (Steps~1--60 train on LIBERO-90, Object, Goal, and LIBERO-10, while Steps~61--120 add LIBERO-Spatial). To separate interface syntax from physical priors, we compare \textbf{Qwen3.8-27B (Unaligned)}, \textbf{Qwen3.8-27B (Aligned)}, and \textbf{MidRobo (Aligned)}, where both aligned policies first share an identical 54-step pure-RGB format alignment on a small disjoint trajectory-and-replay mix. Step-120 checkpoints are evaluated across LIBERO-2000 and 11 unseen perturbation axes in LIBERO-PRO~\cite{zhou2025liberopro} and LIBERO-Plus~\cite{fei2025liberoplus}.

\begin{figure}[!t]
\centering
\includegraphics[width=0.98\linewidth]{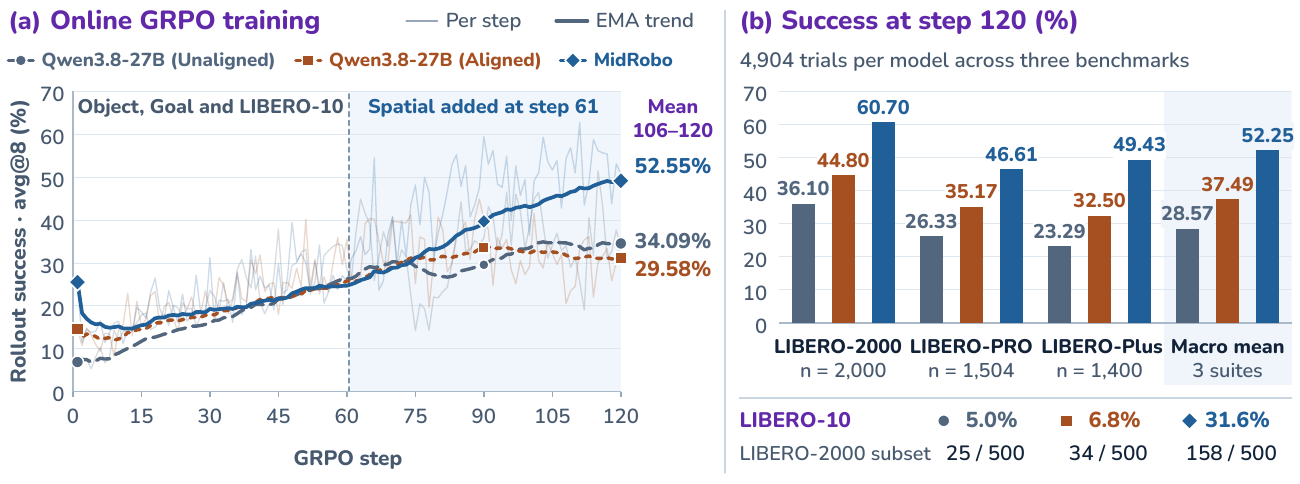}
\caption{\textbf{Matched single-environment pure-RGB online RL ablation.} (a)~Online \code{avg@8} rollout trajectories (per-step and EMA) across 120 GRPO steps, with LIBERO-Spatial added at Step~61. (b)~Step-120 success rates across LIBERO-2000, OOD suites, and macro average ($N{=}4{,}904$ per policy; LIBERO-10 sub-scores shown below bars).}
\label{fig:single_env_rl}
\end{figure}

\begin{table}[!t]
\centering
\caption{Single-environment pure-RGB online GRPO training dynamics across 120 steps (8 rollouts/prompt; All-Pass and All-Fail report zero-gradient saturated and failed group shares; LIBERO-Spatial enters at Step~61).}
\label{tab:rawrgb_online}
\footnotesize
\setlength{\tabcolsep}{4.5pt}
\resizebox{\linewidth}{!}{%
\begin{tabular}{@{}l c c c c c c@{}}
\toprule
\textbf{Training Window} & \textbf{MidRobo \code{avg@8}} & \thead{\textbf{MidRobo}\\\textbf{All-Pass / All-Fail}} & \textbf{MidRobo Turns} & \thead{\textbf{Qwen3.8-27B (Unaligned)}\\\textbf{\code{avg@8}}} & \thead{\textbf{Qwen3.8-27B (Unaligned)}\\\textbf{All-Pass / All-Fail}} & \textbf{\code{avg@8} $\Delta$} \\
\midrule
Steps 1--15 (Phase 1) & \textbf{15.46\%} & 0.11\% / 52.56\% & 13.06 & 10.97\% & 0.40\% / 63.64\% & \gain{+4.49~pp} \\
Steps 16--30 (Phase 1) & \textbf{20.89\%} & 0.81\% / 47.02\% & 11.71 & 17.97\% & 1.48\% / 58.13\% & \gain{+2.92~pp} \\
Steps 46--60 (Phase 1 end) & 27.33\% & 3.32\% / 42.10\% & 10.44 & \textbf{29.69\%} & 12.01\% / 53.47\% & \drop{-2.36~pp} \\
Steps 61--75 (Phase 2 +Spatial) & \textbf{36.02\%} & 8.40\% / 32.22\% & 9.38 & 32.57\% & 21.14\% / 52.59\% & \gain{+3.45~pp} \\
\hirow \textbf{Steps 76--90 (Phase 2)} & \textbf{46.15\%} & \textbf{20.99\% / 30.25\%} & 8.11 & 28.48\% & 15.56\% / 50.00\% & \gain{+17.67~pp} \\
\hirow \textbf{Steps 91--105 (Phase 2)} & \textbf{49.98\%} & \textbf{31.06\% / 33.18\%} & \textbf{7.03} & 39.35\% & 27.35\% / 45.64\% & \gain{+10.63~pp} \\
\hirow \textbf{Steps 106--120 (Final)} & \textbf{52.55\%} & \textbf{35.24\% / 28.09\%} & 7.67 & 34.09\% & 20.22\% / 50.08\% & \gain{+18.46~pp} \\
\midrule
\textbf{Single-Step Peak} & \textbf{62.85\%} (S111) & \textbf{44.44\% / 22.22\%} & 7.12 & 51.54\% (S115) & 36.15\% / 36.15\% & \gain{+11.31~pp} \\
\bottomrule
\end{tabular}%
}
\end{table}

\paragraph{Curriculum Scaling vs.\ Multi-Task Stagnation}
MidRobo starts with stronger cold-start rollouts and markedly fewer all-fail zero-gradient groups than the base model (Table~\ref{tab:rawrgb_online}, Figure~\ref{fig:single_env_rl}a). While the un-mid-trained baselines gradually catch up within the narrower Phase~1 distribution, incorporating LIBERO-Spatial at Step~61 exposes a clear generalization divide, as both Qwen3.8-27B variants plateau under cross-task interference whereas MidRobo continues scaling rollout success through Step~120 while nearly halving online interaction turns from cold start.

\begin{table}[!t]
\centering
\caption{Matched Step-120 single-environment pure-RGB online RL evaluation across in-domain LIBERO suites and 11 unseen OOD perturbation axes ($N{=}4{,}904$ episodes per policy; expanded Multi-Env RL probe in Appendix~\ref{app:error_taxonomy}, Table~\ref{tab:ood_full_11axis}).}
\label{tab:single_env_s120}
\footnotesize
\renewcommand{\arraystretch}{1.06}
\setlength{\tabcolsep}{4.6pt}
\resizebox{\linewidth}{!}{%
\begin{tabular}{@{}l c c c c@{}}
\toprule
\textbf{Benchmark / Perturbation Axis} & \thead{\textbf{Qwen3.8-27B}\\\textbf{(Unaligned)}} & \thead{\textbf{Qwen3.8-27B}\\\textbf{(Aligned)}} & \thead{\textbf{MidRobo}\\\textbf{(Aligned)}} & \thead{\textbf{$\Delta$ vs.\ Aligned}\\\textbf{Qwen3.8-27B}} \\
\midrule
\textbf{Held-out Val-400 (seeds 40--49, $N{=}400$)} & 23.75\% & 46.25\% & \textbf{49.00\%} & \gain{+2.75~pp} \\
\subrow Spatial / Object / Goal / L10 ($N{=}100$ each) & 26 / 41 / 20 / 8\% & 57 / \textbf{80} / 42 / 6\% & \textbf{72} / 58 / \textbf{43} / \textbf{23\%} & +15.0 / -22.0 / +1.0 / +17.0~pp \\
\textbf{LIBERO-2000 (all 50 seeds, $N{=}2{,}000$)}$^\dagger$ & 36.10\% & 44.80\% & \textbf{60.70\%} & \gain{+15.90~pp} \\
\subrow Spatial / Object / Goal / L10 ($N{=}500$ each) & 42.4 / 65.8 / 31.2 / 5.0\% & 52.0 / 74.8 / 45.6 / 6.8\% & \textbf{74.8 / 85.6 / 50.8 / 31.6\%} & +22.8 / +10.8 / +5.2 / +24.8~pp \\
\midrule
\textbf{LIBERO-PRO 4-Axis Total ($N{=}1{,}504$)} & 26.33\% & 35.17\% & \textbf{46.61\%} & \gain{+11.44~pp} \\
\subrow \code{language} $\cdot$ Instruction ($N{=}396$) & 36.36\% & 44.70\% & \textbf{56.31\%} & \gain{+11.61~pp} \\
\subrow \code{object} $\cdot$ Object Swap ($N{=}369$) & 27.37\% & 33.33\% & \textbf{54.74\%} & \gain{+21.41~pp} \\
\subrow \code{swap} $\cdot$ Spatial Swap ($N{=}379$) & 22.96\% & 27.97\% & \textbf{38.79\%} & \gain{+10.82~pp} \\
\subrow \code{task} $\cdot$ Task Logic ($N{=}360$) & 17.78\% & 34.17\% & \textbf{35.83\%} & \gain{+1.66~pp} \\
\midrule
\textbf{LIBERO-Plus 7-Axis Total ($N{=}1{,}400$)} & 23.29\% & 32.50\% & \textbf{49.43\%} & \gain{+16.93~pp} \\
\subrow \code{background} $\cdot$ Texture ($N{=}200$) & 23.50\% & 43.00\% & \textbf{54.50\%} & \gain{+11.50~pp} \\
\subrow \code{robot} $\cdot$ Initial Pose ($N{=}200$) & 24.50\% & 33.50\% & \textbf{56.50\%} & \gain{+23.00~pp} \\
\subrow \code{light} $\cdot$ Lighting ($N{=}200$) & 26.50\% & 36.50\% & \textbf{59.00\%} & \gain{+22.50~pp} \\
\subrow \code{language} $\cdot$ Phrasing ($N{=}200$) & 31.00\% & 33.00\% & \textbf{53.00\%} & \gain{+20.00~pp} \\
\subrow \code{layout} $\cdot$ Layout ($N{=}200$) & 23.50\% & 33.50\% & \textbf{47.50\%} & \gain{+14.00~pp} \\
\subrow \code{camera} $\cdot$ Viewpoint ($N{=}200$) & 24.00\% & 32.00\% & \textbf{49.00\%} & \gain{+17.00~pp} \\
\subrow \code{noise} $\cdot$ Sensor Noise ($N{=}200$) & 10.00\% & 16.00\% & \textbf{26.50\%} & \gain{+10.50~pp} \\
\midrule
\hirow \starMark\textbf{11-Axis OOD Combined ($N{=}2{,}904$)} & 24.86\% & 33.88\% & \textbf{47.97\%} & \gain{+14.09~pp} \\
\hirow \starMark\textbf{Three-Benchmark Macro Average ($N{=}4{,}904$)} & 28.57\% & 37.49\% & \textbf{52.25\%} & \gain{+14.76~pp} \\
\midrule
Mean successful turns (L-2000 / OOD) & 4.06 / 4.11 & 1.15 / 1.19 & \textbf{2.36 / 2.31} & +1.21 / +1.12 \\
Parse-drift episode rate ($N{=}4{,}904$) & \drop{100.00\%} & 2.16\% & \textbf{0.00\%} & \gain{-2.16~pp} \\
\bottomrule
\end{tabular}%
}
\par\vspace{2pt}{\raggedright\footnotesize \textit{Note:} GRPO uses 32 filtered prompt groups $\times$ 8 rollouts/step ($T{=}1.0$), constant LR $10^{-6}$, no KL penalty, \code{[Thinking: on]}, and eval $T{=}0.2$. Aligned policies share 54-step pure-RGB SFT (batch size 24, cosine LR $5{\times}10^{-6}{\rightarrow}5{\times}10^{-7}$) on 278 disjoint pure-RGB trajectories + 360 multimodal/code replay samples. $^\dagger$Seeds 0--39 participate in online rollouts, while Val-400 (seeds 40--49) and all 2,904 OOD episodes remain strictly unseen.\par}
\end{table}

\paragraph{Preventing Open-Loop Shortcut Collapse Across 11 OOD Axes}
Step-120 evaluations (Table~\ref{tab:single_env_s120}, Figure~\ref{fig:single_env_rl}b) show that 54-step format alignment largely eliminates syntax parse drift on Qwen3.8-27B yet still trails MidRobo across in-domain suites and every one of the 11 unseen OOD perturbation axes. Turn distributions reveal the underlying behavioral divergence. Unaligned Qwen3.8-27B expends extra turns recovering from retryable format errors, whereas aligned Qwen3.8-27B exploits the length-efficiency bonus by collapsing into single-turn open-loop guessing, emitting an entire multi-action script alongside \code{done()} in Turn~1 without checking post-action camera views. While viable on short-horizon picks, this open-loop shortcut fails almost completely on compositional LIBERO-10. MidRobo instead sustains a two-to-three-turn visual verification loop, achieving nearly five-fold higher completion on LIBERO-10 than the aligned baseline and delivering broad gains across initial-pose, lighting, object-swap, instruction, and camera-viewpoint shifts (paired with calibrated multi-view triangulation and contact-descent primitives in the sandbox).

\paragraph{Upper-Bound Probe under Expanded Pure-RGB RL}
Beyond this matched single-environment comparison, we also probe MidRobo's pure-RGB ceiling when removing length penalties in favor of a binary outcome reward ($1/0$) and extending online GRPO for 120 additional updates across an expanded 134-scenario pure-RGB rollout pool spanning single-arm LIBERO and Isaac Sim dual-arm tabletop and whiteboard tasks (\textbf{MidRobo Multi-Env RL}, with full per-axis results, OOD profile, and terminal failure taxonomy in Appendix~\ref{app:error_taxonomy}, Table~\ref{tab:ood_full_11axis} and Figure~\ref{fig:ood_11axis}). Free from length pressure, rollouts allocate additional multi-turn recovery steps when needed, more than doubling compositional LIBERO-10 completion (to 78.0\%), raising LIBERO-2000 and 11-axis unseen OOD accuracy to 85.55\% and 67.91\%, and cutting premature false \code{done()} terminations by over four-fifths.

\subsection{Spatial Grounding and General Multimodal Retention}
\label{sec:native_vlm_code}

Finally, because continual training on robot trajectories and code risks narrowing visual representations toward simulator frames, we verify spatial perception and general visual-language retention across 19 public benchmarks (Table~\ref{tab:vlm_summary}, with full per-benchmark scores in Appendix~\ref{app:vlm_full}, Table~\ref{tab:vlm_20bench}). Across the 10 embodied and spatial suites, mid-training strengthens multi-view viewpoint reasoning and 2D relational and affordance localization (led by MMSI-Bench, EmbSpatial-Bench, BLINK, and Where2Place), while pure 3D scene-reasoning benchmarks (3DSRBench and SAT-Val) settle near baseline after annealing. Across the 9 general multimodal suites, co-training preserves broad visual-language competence without catastrophic forgetting and improves mathematical-visual reasoning on MathVista-Mini. Comparing the two mid-training stages, zero-repeat cosine annealing trades less than half a percentage point in overall VLM macro accuracy against main mid-training in exchange for rebounding point-level affordance accuracy and internalizing direct-output control flow (Appendix~\ref{app:cooling_dual_mode}), supporting its selection as our unified manipulation backbone.

\begin{table}[!ht]
\centering
\caption{Category macro-average accuracy (\%) across 19 public spatial and general multimodal benchmarks (35,596 instances; greedy $T{=}0.0$, \code{[Thinking: off]}; per-benchmark breakdown in Appendix~\ref{app:vlm_full}, Table~\ref{tab:vlm_20bench}).}
\label{tab:vlm_summary}
\footnotesize
\setlength{\tabcolsep}{5pt}
\begin{tabularx}{\linewidth}{@{}Y r c c c c@{}}
\toprule
\textbf{Benchmark Category} & \textbf{Instances $N$} & \textbf{Qwen3.8-27B} & \thead{\textbf{MidRobo}\\\textbf{Main (4.45B)}} & \thead{\textbf{MidRobo}\\\textbf{+ Anneal (0.37B)}} & \thead{\textbf{Main / Anneal}\\\textbf{$\Delta$ vs.\ Qwen3.8-27B}} \\
\midrule
Embodied-Visual \& Spatial (10 suites) & 19,337 & 66.56\% & \textbf{70.05\%} & 69.30\% & \gain{+3.49} / \gain{+2.74~pp} \\
General Multimodal \& Reasoning (9 suites) & 16,259 & 75.81\% & \textbf{77.19\%} & 77.02\% & \gain{+1.38} / \gain{+1.21~pp} \\
\midrule
\hirow \starMark\textbf{19-Suite Overall Macro Average} & \textbf{35,596} & 70.94\% & \textbf{73.43\%} & 72.95\% & \gain{+2.49} / \gain{+2.01~pp} \\
\bottomrule
\end{tabularx}
\end{table}

\section{Related Work}
\label{sec:related}

\paragraph{Code as Policies and Robot Coding Agents}
Code as Policies (CaP)~\cite{liang2023code} pioneered controlling robots by generating executable programs with language models, which subsequent work extended to situated program planning, 3D value maps, and keypoint constraint solving~\cite{singh2023progprompt,huang2023voxposer,huang2024rekep}. Recent studies further explore closed-loop replanning and code-skill self-evolution~\cite{fu2026capx,naouali2026vlcp,bagherieh2026amp,jia2026agp}, unified code-action architectures~\cite{chu2026openrua,wang2026justrua,wen2026roborsi}, and execution sandboxes and interface benchmarks~\cite{qu2026roboharness,chen2026ruibench}. However, pipelines relying on proprietary cloud models (such as SOLVE~\cite{li2026solve}) often incur multi-minute episode latencies, while verbose wrapper templates substantially inflate inference overhead on open models~\cite{si2026pyrualean}. MidRobo targets local open-weight multimodal backbones, combining boilerplate-free loop compilation with mid-training to preserve programmatic expressiveness while reducing token overhead and visual round-trips.

\paragraph{Post-Training for Open-Weight Robot Agents}
To adapt open-weight multimodal models for manipulation, recent methods primarily apply teacher distillation and in-domain supervised fine-tuning~\cite{fan2026captain,dai2026embodyagent,guo2026fastrua}, multi-turn online reinforcement learning~\cite{li2026roboharnessrl,tang2026pear}, or specialized spatial action-primitive mappings~\cite{guo2026nanoastra,yi2026easg}. In parallel, mainstream VLA models train low-level imitation policies via discretized action tokens or continuous diffusion and flow heads~\cite{brohan2023rt2,kim2024openvla,black2024pi0,bjorck2025gr00tn1}, while embodied reasoning models emphasize offline physical chain-of-thought construction~\cite{zawalski2024ecot,nvidia2025cosmosreason1,geminirobotics2025}. These approaches optimize within a target domain or action head during post-training, whereas MidRobo compiles cross-morphology open-source manipulation experience into the backbone prior to post-training, providing a reusable initialization across tasks and adaptation algorithms.

\paragraph{Agentic and Embodied Mid-Training}
Mid-training has proven effective at shaping domain inductive biases for reasoning and tool-use agents~\cite{liu2025midtraining}. For example, MidTool~\cite{jiang2026midtool} synthesizes tool documentation and interaction traces to instill generalizable interface-calling and error-recovery priors into language models. In embodied AI, SpatialVLM~\cite{chen2024spatialvlm}, RoboPoint~\cite{yuan2024robopoint}, and MolmoAct~\cite{lee2025molmoact} strengthen static visual localization via spatial question answering and affordance synthesis, while EmbodiedMidtrain~\cite{du2026embodiedmidtrain} uses static image descriptions to assist downstream adaptation toward continuous action heads. By contrast, MidRobo relies exclusively on public open-source data and extends deterministic code compilation and kinematic verification to multi-turn closed-loop programmatic control across 50 robot embodiments, directly building cross-morphology kinematic motion sequencing and closed-loop action-code priors.

\section{Limitations and Future Outlook}
\label{sec:limitations}

Despite consistent gains across simulation suites and adaptation paradigms, several limitations point to concrete directions for future work:

\begin{enumerate}
\item \textbf{From turn-blocking execution to real-time asynchronous streaming control:} Current training and evaluation operate in a non-real-time, turn-blocking loop where the robot pauses while awaiting the next decoded code block. Notably, MidRobo's structure of emitting continuous free-space motions as looped waypoint sequences during non-emergency steady-state execution aligns naturally with real-time asynchronous lookahead control~\cite{black2025rtc}, where low-latency greedy decoding predicts upcoming poses ahead of time while visual state assessment and next-step prefetching run concurrently with physical motion. A promising next step is integrating our loop-compacted code priors and dual-mode reasoning into continuous video-stream asynchronous execution pipelines to enable overlapping inference and motion alongside instant interruption and replanning under unexpected disturbances.
\item \textbf{Robot morphology and end-effector scope:} Although our corpus spans 50 robot embodiments, the current control interface primarily targets single-arm, tabletop bimanual, and upper-body humanoid rigid manipulators equipped with 1-DoF parallel-jaw grippers (quasi-static manipulation via $SE(3)$ end-effector poses and open/close primitives). It does not yet cover high-DoF multi-finger dexterous in-hand manipulation, legged whole-body loco-manipulation, or high-frequency force and tactile compliance. Extending programmatic action abstractions to multi-finger joint spaces and force-control primitives remains an important direction.
\item \textbf{Scaling strict zero-repeat curation to full main mid-training:} While the 0.37B cosine annealing phase enforces strict zero-repeat ($1.00\times$) curation, the 4.45B main mid-training corpus permits up to $4\times$ resampling. Scaling zero-repeat curation across larger main mid-training pools and broader model sizes via automated multimodal quality filtering is a natural extension.
\item \textbf{Interactive code corpora, real-hardware deployment, and vision-encoder scaling:} While Pillar~\texttt{C} combines agentic coding traces with multi-file repository completion, version diffs, and 3D CAD code, it does not yet include live container-executed test-and-debug rollouts. Moreover, although our mid-training corpus integrates large-scale real-robot trajectories (such as DROID, BridgeData~V2, ALOHA, and AgiBot~World), closed-loop evaluations in this report are conducted across multi-engine physical simulators. Validating closed-loop real-robot deployment under camera calibration tolerances, alongside exploring unfrozen vision encoders during main mid-training, warrants systematic investigation.
\end{enumerate}

\section{Conclusion}
\label{sec:conclusion}

We introduced \textbf{MidRobo}, an embodied mid-training framework that bridges general multimodal pre-training and physical robot post-training using exclusively public open-source data. By pairing boilerplate-free loop-compacted executable Python and switchable dual-mode reasoning with a verified 4.45B four-pillar corpus and 0.37B zero-repeat annealing set across 50 robot embodiments, MidRobo internalizes cross-morphology kinematic motion sequencing, closed-loop contact refinement, online failure recovery, and stable program control flow directly into backbone weights. Initialized from a single unified checkpoint, MidRobo performs closed-loop manipulation out of the box, accelerates downstream fine-tuning across single- and dual-arm suites while activating selective on-demand reasoning, prevents open-loop shortcut collapse while scaling across 11-axis unseen perturbations under pure-RGB online reinforcement learning, and strengthens multi-view spatial and affordance grounding without eroding general multimodal understanding. More broadly, our results show that fragmented public robot logs can be compiled into a reusable, hardware-agnostic mid-training foundation that improves downstream robot adaptation across diverse tasks and post-training paradigms.

\FloatBarrier
\bibliographystyle{unsrtnat}
{\small\bibliography{references}}

\clearpage
\appendix
\section{Supplementary Experimental Diagnostics}
\label{app:diagnostics}

This appendix provides task-level SFT breakdowns, in-training dual-mode control-flow evolution, expanded pure-RGB RL ceiling-probe and terminal failure diagnostics, and per-benchmark multimodal evaluation scores supplementing Section~\ref{sec:eval}.

\subsection{Task-Level Breakdown of Downstream SFT}
\label{app:sft_breakdown}

Table~\ref{tab:sft_task_breakdown} disaggregates the RGB-D code supervised fine-tuning results of Section~\ref{sec:sft} across all 92 individual tasks. MidRobo + SFT outperforms or matches Qwen3.8-27B + SFT on the vast majority of tasks, with gains concentrating on the 50-task bimanual RoboTwin-250 suite, halving the share of zero-score tasks while increasing perfect-score tasks and unlocking articulated manipulation tasks where the baseline fails completely. On RoboDojo-328, MidRobo + SFT improves both sub-suites and eliminates all 5 runtime API exceptions observed on the baseline.

\begin{table}[!htbp]
\centering
\caption{Task-level win/tie/loss (MidRobo + SFT vs.\ Qwen3.8-27B + SFT) and extreme-score shares across 92 tasks under RGB-D code SFT.}
\label{tab:sft_task_breakdown}
\footnotesize
\setlength{\tabcolsep}{4.5pt}
\begin{tabularx}{\linewidth}{@{}l c c c c Y@{}}
\toprule
\textbf{Benchmark} & \textbf{Tasks} & \textbf{W / T / L} & \textbf{Zero-Score Share} & \textbf{Full-Score Share} & \textbf{Representative Gains (Qwen3.8-27B $\rightarrow$ MidRobo)} \\
\midrule
LIBERO-2000 & 40 & \textbf{15 / 19 / 6} & ---$^\dagger$ & ---$^\dagger$ & \code{object\_t7} (32\%$\rightarrow$66\%), \code{goal\_t5} (76\%$\rightarrow$100\%), \code{object\_t4} (60\%$\rightarrow$80\%) \\
\hirow \textbf{RoboTwin-250} & \textbf{50} & \textbf{24 / 18 / 8} & \textbf{30.0\% $\rightarrow$ 14.0\% (-16.0~pp)} & \textbf{16.0\% $\rightarrow$ 26.0\% (+10.0~pp)} & \code{turn\_switch} (0\%$\rightarrow$60\%), \code{open\_microwave} (0\%$\rightarrow$40\%), \code{move\_playingcard} (20\%$\rightarrow$100\%) \\
RoboDojo-328 & 2 & \textbf{2 / 0 / 0} & 0.0\% $\rightarrow$ 0.0\% & 0.0\% $\rightarrow$ 0.0\% & \code{general\_pickup} (80.37\%$\rightarrow$84.66\%), \code{align\_blocks} (42.42\%$\rightarrow$47.27\%) \\
\midrule
\textbf{Total} & \textbf{92} & \textbf{41 / 37 / 14} & \multicolumn{2}{c}{\textbf{10 zero-score breakthroughs vs.\ 2 regressions}} & Largest gains on high-diversity dual-arm suites, hinges, and tool use \\
\bottomrule
\multicolumn{6}{@{}l@{}}{\footnotesize $^\dagger$Zero- and full-score task shares are tracked on 50-task RoboTwin-250 (5 seeds/task) and RoboDojo-328.}
\end{tabularx}
\end{table}

\subsection{Reasoning Internalization Across Cosine Annealing}
\label{app:cooling_dual_mode}

Table~\ref{tab:cooling_dual_mode} tracks zero-fine-tuning performance and Python control-flow statistics across main mid-training checkpoints and cosine annealing on held-out LIBERO-40 (using a lightweight raw-RGB monitoring probe distinct from the RGB-D coordinate protocol in Section~\ref{sec:zeroshot_control}). During high-learning-rate main mid-training, explicit reasoning (\code{ON}) breaks cold-start first while direct output (\code{OFF}) steadily internalizes \code{for}-loop structure yet fluctuates in task completion. Across the 0.37B zero-repeat cosine annealing stage, conditional branching (\code{if}) usage jumps sharply, allowing direct output to surpass same-checkpoint explicit reasoning at lower token and latency cost, confirming that annealing consolidates defensive control flow into the direct-output pathway.

\begin{table}[!htbp]
\centering
\caption{Zero-fine-tuning direct-output (\code{OFF}) versus explicit-reasoning (\code{ON}) accuracy, token/time cost, and Python control-flow rates across mid-training and cosine annealing on the raw-RGB LIBERO-40 probe ($N{=}40$).}
\label{tab:cooling_dual_mode}
\footnotesize
\setlength{\tabcolsep}{4.5pt}
\resizebox{\linewidth}{!}{%
\begin{tabular}{@{}l c c c c c@{}}
\toprule
\textbf{Training Stage (Tokens)} & \textbf{\code{OFF} Success} & \textbf{\code{OFF} Tokens / Time} & \textbf{\code{ON} Success} & \textbf{\code{ON} Tokens / Time} & \textbf{Control-Flow \& Dual-Mode Behavior} \\
\midrule
Early Main ($\sim$0.45--1.34B) & 0.0\% & 317--2,152 / 21.2--67.6~s & 5.0\% & 1,984--2,392 / 56.6--81.7~s & \code{ON} scores first; \code{for} starts at 62.5\% \\
Mid Main ($\sim$1.78B) & 2.5\% & 1,311 / 60.0~s & \textbf{12.5\%} & 1,903 / 78.9~s & \code{ON} reaches main-phase peak of 12.5\% \\
Mid-Late Main ($\sim$2.23--2.68B) & 5.0\% / 0.0\% & 1,529--1,685 / 51.5--60.3~s & 10.0\% & 2,287--2,326 / 60.9--72.3~s & \code{ON} steady, \code{OFF} fluctuates at high LR \\
Late Main ($\sim$3.12--4.01B) & 7.5\% / 5.0\% & 1,536--1,696 / 61.2--111.3~s & 10.0\% / 7.5\% & 2,562--2,711 / 80.3--171.4~s & Main-phase \code{OFF} local peak of 7.5\% \\
Main Endpoint (4.45B) & 0.0\% & 1,680 / 60.1~s & 10.0\% & 2,587 / 71.6~s & \code{for} reaches 90.0\%; \code{if} at 15.0\% \\
\midrule
\hirow \starMark\textbf{Cosine Annealing (+0.37B)} & \textbf{15.0\%} & \textbf{1,632 / 52.1~s} & 10.0\% & 2,141 / 64.7~s & \textbf{\code{if} +32.5~pp (47.5\%); \code{OFF} leads \code{ON} by +5.0~pp} \\
\bottomrule
\end{tabular}%
}
\end{table}

\subsection{Expanded Pure-RGB RL Ceiling Probe and Terminal Failure Taxonomy}
\label{app:error_taxonomy}

\begin{figure}[!t]
\centering
\includegraphics[width=0.98\linewidth]{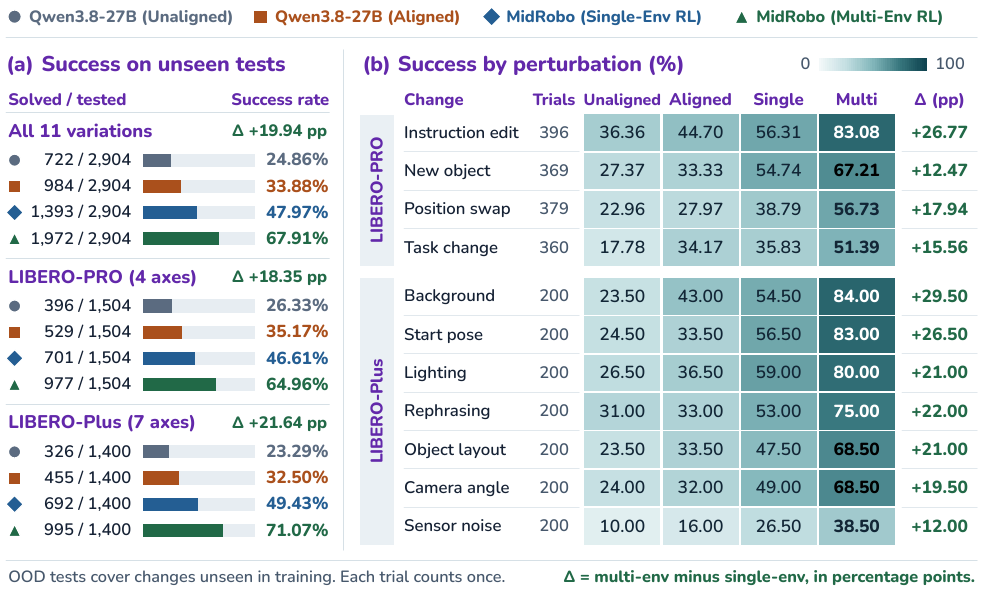}
\caption{\textbf{Pure-RGB 11-axis out-of-distribution generalization ($N{=}2{,}904$ unseen episodes).} (a)~Aggregate and suite-level success rates across LIBERO-PRO (4 axes) and LIBERO-Plus (7 axes). (b)~Per-axis success breakdown, with $\Delta$ reporting Stage-2 Multi-Env versus Stage-1 Single-Env MidRobo gains.}
\label{fig:ood_11axis}
\end{figure}

To explore MidRobo's pure-RGB performance ceiling beyond the matched 120-step single-environment ablation of Section~\ref{sec:pure_rgb}, \textbf{MidRobo (Multi-Env RL)} warm-starts from the Stage-1 single-environment MidRobo policy and runs 120 additional GRPO updates (\code{[Thinking: on]}, rollout $T{=}1.0$, eval $T{=}0.2$) under a pure binary outcome reward ($1/0$, removing the token-length bonus) across a 134-scenario pure-RGB rollout pool spanning single-arm LIBERO and Isaac Sim dual-arm tabletop and whiteboard tasks (6,560 configured episodes). Table~\ref{tab:ood_full_11axis} and Figure~\ref{fig:ood_11axis} report the resulting in-domain and 11-axis unseen OOD evaluation alongside the mutually exclusive OOD terminal failure taxonomy and successful-episode turn distributions across all four pure-RGB RL policies.

Three behavioral patterns emerge across Panel~(I) and Panel~(II). First, unaligned Qwen3.8-27B incurs retryable syntax parse errors in every episode, stretching all successful rollouts to three or more turns. While 54-step format alignment suppresses parse drift on aligned Qwen3.8-27B, nearly nine-tenths of its OOD successes terminate immediately in Turn~1 without post-action visual verification. Second, MidRobo (Single-Env RL) eliminates parse drift completely and executes predominantly in a two-turn closed loop (act in Turn~1, verify visually in Turn~2). Third, removing length penalties under the expanded schedule improves every perturbation axis in LIBERO-PRO and LIBERO-Plus (Figure~\ref{fig:ood_11axis}), doubles the share of successful OOD episodes allocating three or more turns for multi-step recovery, and slashes premature false \code{done()} terminations. Remaining failures consist almost entirely of motion-step budget exhaustion (94.2\% of failed OOD episodes) during repeated contact re-grasping without depth sensing.

\begin{table}[!t]
\centering
\caption{Pure-RGB in-domain and 11-axis OOD success rates ($N{=}4{,}904$) unified with unseen OOD terminal failure modes and turn splits ($N{=}2{,}904$) comparing Stage-1 single-environment policies and the Stage-2 MidRobo Multi-Env RL ceiling probe.}
\label{tab:ood_full_11axis}
\footnotesize
\renewcommand{\arraystretch}{1.05}
\setlength{\tabcolsep}{4.2pt}
\resizebox{\linewidth}{!}{%
\begin{tabular}{@{}l c c c c c@{}}
\toprule
\textbf{Benchmark / Diagnostic Metric} & \thead{\textbf{Qwen3.8-27B}\\\textbf{(Unaligned)}} & \thead{\textbf{Qwen3.8-27B}\\\textbf{(Aligned)}} & \thead{\textbf{MidRobo}\\\textbf{(Single-Env RL)}} & \thead{\textbf{MidRobo}\\\textbf{(Multi-Env RL)}} & \thead{\textbf{Multi vs.\ Single}\\\textbf{MidRobo $\Delta$}} \\
\midrule
\multicolumn{6}{@{}l}{\textit{(I) In-Domain and 11-Axis Unseen OOD Success Rates ($N{=}4{,}904$ episodes per policy)}} \\
\addlinespace[1pt]
\textbf{Held-out Val-400 ($N{=}400$)} & 23.75\% & 46.25\% & 49.00\% & \textbf{71.50\%} & \gain{+22.50~pp} \\
\textbf{LIBERO-2000 ($N{=}2{,}000$)} & 36.10\% & 44.80\% & 60.70\% & \textbf{85.55\%} & \gain{+24.85~pp} \\
\subrow Spatial / Object / Goal / L10 ($N{=}500$ each) & 42.4 / 65.8 / 31.2 / 5.0\% & 52.0 / 74.8 / 45.6 / 6.8\% & 74.8 / 85.6 / 50.8 / 31.6\% & \textbf{79.8 / 96.4 / 88.0 / 78.0\%} & +5.0 / +10.8 / +37.2 / +46.4~pp \\
\textbf{LIBERO-PRO 4-Axis Total ($N{=}1{,}504$)} & 26.33\% & 35.17\% & 46.61\% & \textbf{64.96\%} & \gain{+18.35~pp} \\
\subrow \code{language} $\cdot$ Instruction ($N{=}396$) & 36.36\% & 44.70\% & 56.31\% & \textbf{83.08\%} & +26.77~pp \\
\subrow \code{object} $\cdot$ Object Swap ($N{=}369$) & 27.37\% & 33.33\% & 54.74\% & \textbf{67.21\%} & +12.47~pp \\
\subrow \code{swap} $\cdot$ Spatial Swap ($N{=}379$) & 22.96\% & 27.97\% & 38.79\% & \textbf{56.73\%} & +17.94~pp \\
\subrow \code{task} $\cdot$ Task Logic ($N{=}360$) & 17.78\% & 34.17\% & 35.83\% & \textbf{51.39\%} & +15.56~pp \\
\textbf{LIBERO-Plus 7-Axis Total ($N{=}1{,}400$)} & 23.29\% & 32.50\% & 49.43\% & \textbf{71.07\%} & \gain{+21.64~pp} \\
\subrow \code{background} $\cdot$ Texture ($N{=}200$) & 23.50\% & 43.00\% & 54.50\% & \textbf{84.00\%} & +29.50~pp \\
\subrow \code{robot} $\cdot$ Initial Pose ($N{=}200$) & 24.50\% & 33.50\% & 56.50\% & \textbf{83.00\%} & +26.50~pp \\
\subrow \code{light} $\cdot$ Lighting ($N{=}200$) & 26.50\% & 36.50\% & 59.00\% & \textbf{80.00\%} & +21.00~pp \\
\subrow \code{language} $\cdot$ Phrasing ($N{=}200$) & 31.00\% & 33.00\% & 53.00\% & \textbf{75.00\%} & +22.00~pp \\
\subrow \code{layout} $\cdot$ Layout ($N{=}200$) & 23.50\% & 33.50\% & 47.50\% & \textbf{68.50\%} & +21.00~pp \\
\subrow \code{camera} $\cdot$ Viewpoint ($N{=}200$) & 24.00\% & 32.00\% & 49.00\% & \textbf{68.50\%} & +19.50~pp \\
\subrow \code{noise} $\cdot$ Sensor Noise ($N{=}200$) & 10.00\% & 16.00\% & 26.50\% & \textbf{38.50\%} & +12.00~pp \\
\hirow \starMark\textbf{11-Axis OOD Combined ($N{=}2{,}904$)} & 24.86\% & 33.88\% & 47.97\% & \textbf{67.91\%} & \gain{+19.94~pp} \\
\hirow \starMark\textbf{Three-Benchmark Macro Average ($N{=}4{,}904$)} & 28.57\% & 37.49\% & 52.25\% & \textbf{73.86\%} & \gain{+21.61~pp} \\
Mean successful turns (LIBERO-2000) & 4.06 & 1.15 & 2.36 & 2.59 & +0.23 \\
Overall parse-drift episode rate ($N{=}4{,}904$) & \drop{100.00\%} & 2.16\% & \textbf{0.00\%} & 0.02\% & +0.02~pp \\
\midrule
\multicolumn{6}{@{}l}{\textit{(II) Unseen 11-Axis OOD Terminal Failure Taxonomy and Turn Split ($N{=}2{,}904$ episodes)}$^\dagger$} \\
\addlinespace[1pt]
Budget exhaustion (motion-step limit) & 67.39\% & 61.16\% & 46.56\% & \textbf{30.23\%} & \gain{-16.33~pp} \\
Premature false \code{done()} & 7.54\% & 4.58\% & 4.86\% & \textbf{0.83\%} & \gain{-4.03~pp} \\
Turn-cap limit & 0.21\% & 0.24\% & 0.55\% & 1.03\% & +0.48~pp \\
Fatal execution abort & \textbf{0.00\%} & 0.14\% & 0.07\% & \textbf{0.00\%} & -0.07~pp \\
Retryable parse-drift / exec-error rate & \drop{100.00} / 4.41\% & 2.27 / 2.13\% & \textbf{0.00 / 0.62\%} & 0.03 / 1.72\% & +0.03 / +1.10~pp \\
Successful-episode turn split (1 / 2 / ${\ge}3$ turns) & 0.0 / 0.0 / 100.0\% & \drop{87.1} / 9.2 / 3.7\% & 0.0 / 88.3 / 11.7\% & 0.0 / 74.9 / \textbf{25.1\%} & 0.0 / -13.4 / \gain{+13.4~pp} \\
\bottomrule
\end{tabular}%
}
\par\vspace{2pt}{\raggedright\footnotesize \textit{Note:} $^\dagger$Across the 2,904 OOD episodes, \textit{11-Axis OOD Combined} success and the four failure rows (\textit{Budget exhaustion}, \textit{Premature false} \code{done()}, \textit{Turn-cap limit}, and \textit{Fatal execution abort}) are mutually exclusive and sum to 100\%. Parse errors return as retryable turn feedback (0.00\% parse-abort rate across all policies, whereas Qwen3.8-27B Unaligned accumulates 4,680 retryable parse errors).\par}
\end{table}

\FloatBarrier
\subsection{Per-Benchmark Spatial and General Multimodal Results}
\label{app:vlm_full}

Table~\ref{tab:vlm_20bench} reports per-benchmark accuracy across all 19 public spatial and general multimodal suites summarized in Section~\ref{sec:native_vlm_code} (Table~\ref{tab:vlm_summary}).

\begin{table}[!ht]
\centering
\caption{Per-instance accuracy (\%) across 19 public spatial and general multimodal benchmarks (35,596 instances; greedy $T{=}0.0$, \code{[Thinking: off]}) comparing Qwen3.8-27B, 4.45B main mid-training, and 0.37B cosine annealing.}
\label{tab:vlm_20bench}
\footnotesize
\renewcommand{\arraystretch}{1.08}
\setlength{\tabcolsep}{4.8pt}
\begin{tabularx}{\linewidth}{@{}Y r c c c c@{}}
\toprule
\textbf{Public Benchmark} & \textbf{Instances $N$} & \textbf{Qwen3.8-27B} & \thead{\textbf{MidRobo}\\\textbf{Main (4.45B)}} & \thead{\textbf{MidRobo}\\\textbf{+ Anneal (0.37B)}} & \thead{\textbf{Main / Anneal}\\\textbf{$\Delta$ vs.\ Qwen3.8-27B}} \\
\midrule
\multicolumn{6}{@{}l}{\textit{(I) Embodied-Visual and Spatial Benchmarks (10 suites, 19,337 instances)}} \\
EmbSpatial-Bench~\cite{du2024embspatial} & 3,640 & 79.56\% & 83.13\% & \textbf{83.49\%} & \gain{+3.57} / \gain{+3.93~pp} \\
ERQA~\cite{geminirobotics2025} & 400 & 51.50\% & 52.75\% & \textbf{53.00\%} & \gain{+1.25} / \gain{+1.50~pp} \\
RoboSpatial-Home~\cite{song2025robospatial} & 350 & 68.00\% & 60.86\% & \textbf{68.29\%} & -7.14 / \gain{+0.29~pp} \\
Where2Place~\cite{yuan2024robopoint} & 100 & 66.00\% & 63.00\% & \textbf{68.00\%} & -3.00 / \gain{+2.00~pp} \\
MMSI-Bench~\cite{yang2025mmsibench} & 1,000 & 32.00\% & \textbf{44.90\%} & 42.70\% & \gain{+12.90} / \gain{+10.70~pp} \\
3DSRBench~\cite{ma2025threedsrbench} & 5,157 & 60.48\% & \textbf{63.08\%} & 60.79\% & \gain{+2.60} / \gain{+0.31~pp} \\
SAT-Val~\cite{ray2024sat} & 4,001 & 74.96\% & \textbf{84.70\%} & 75.33\% & \gain{+9.74} / \gain{+0.37~pp} \\
SAT-Test~\cite{ray2024sat} & 150 & 86.67\% & \textbf{91.33\%} & 88.67\% & \gain{+4.66} / \gain{+2.00~pp} \\
CV-Bench~\cite{tong2024cambrian1}$^\dagger$ & 2,638 & 85.94\% & \textbf{89.23\%} & 88.67\% & \gain{+3.29} / \gain{+2.73~pp} \\
BLINK~\cite{fu2024blink} & 1,901 & 60.44\% & \textbf{67.54\%} & 64.02\% & \gain{+7.10} / \gain{+3.58~pp} \\
\hirow \textbf{10-Suite Spatial Macro Average} & \textbf{19,337} & 66.56\% & \textbf{70.05\%} & 69.30\% & \gain{+3.49} / \gain{+2.74~pp} \\
\midrule
\multicolumn{6}{@{}l}{\textit{(II) General Multimodal and Reasoning Benchmarks (9 suites, 16,259 instances)}} \\
MathVista-Mini~\cite{lu2024mathvista} & 1,000 & 61.80\% & \textbf{72.00\%} & 70.90\% & \gain{+10.20} / \gain{+9.10~pp} \\
MMStar~\cite{chen2024mmstar} & 1,500 & 65.27\% & \textbf{69.00\%} & 68.47\% & \gain{+3.73} / \gain{+3.20~pp} \\
MMMU-Val~\cite{yue2024mmmu} & 900 & 58.56\% & \textbf{60.44\%} & 59.56\% & \gain{+1.88} / \gain{+1.00~pp} \\
MMBench-EN~\cite{liu2024mmbench} (per-row)$^\ddagger$ & 4,377 & 89.81\% & \textbf{90.13\%} & 89.63\% & \gain{+0.32} / -0.18~pp \\
ChartQA~\cite{masry2022chartqa} & 2,500 & 84.32\% & 85.48\% & \textbf{85.80\%} & \gain{+1.16} / \gain{+1.48~pp} \\
HallusionBench~\cite{guan2024hallusionbench} (\code{aAcc})$^\ddagger$ & 1,129 & 73.52\% & \textbf{77.06\%} & 73.25\% & \gain{+3.54} / -0.27~pp \\
OCRBench~\cite{liu2024ocrbench} & 1,000 & \textbf{85.90\%} & 83.00\% & 85.70\% & -2.90 / -0.20~pp \\
AI2D~\cite{kembhavi2016ai2d} & 3,088 & \textbf{86.37\%} & 84.10\% & 85.20\% & -2.27 / -1.17~pp \\
RealWorldQA~\cite{xai2024realworldqa} & 765 & \textbf{76.73\%} & 73.46\% & 74.64\% & -3.27 / -2.09~pp \\
\hirow \textbf{9-Suite General Macro Average} & \textbf{16,259} & 75.81\% & \textbf{77.19\%} & 77.02\% & \gain{+1.38} / \gain{+1.21~pp} \\
\midrule
\hirow \starMark\textbf{19-Suite Overall Macro Average} & \textbf{35,596} & 70.94\% & \textbf{73.43\%} & 72.95\% & \gain{+2.49} / \gain{+2.01~pp} \\
\bottomrule
\multicolumn{6}{@{}p{0.985\linewidth}@{}} {\footnotesize $^\dagger$CV-Bench 4-subtask macro: 86.98 / \textbf{90.29} / 89.73\%. $^\ddagger$MMBench-EN \code{dev} per-row, HallusionBench per-question \code{aAcc}.}
\end{tabularx}
\end{table}

\FloatBarrier
\section{Frozen-Weight Whiteboard Manipulation Showcase}
\label{app:whiteboard}

Beyond standard benchmark evaluations, we construct a qualitative and semi-quantitative showcase in an unseen Isaac Sim dual-arm whiteboard environment ($304\text{ mm} \times 244\text{ mm}$ board, upright pen holder, and three colored whiteboard markers). Rather than claiming mid-training teaches mathematical curve formulas from scratch, this showcase verifies that the frozen mid-trained backbone retains general parametric math and Python state-machine programming abilities while grounding them zero-shot into an unseen dual-arm physical sandbox. To separate intrinsic model generation from external utilities, the environment uses a three-layer modular design. The base layer provides three calibrated cameras and generic motion primitives (including pixel-coordinate \code{anchor} localization), while the utility layer toggles a 2D vector glyph helper (enabled only in Levels 2--4) and a zero-font virtual draftpad supporting inkless self-inspection \code{preview\_strokes()} (enabled only in Level 5). Finally, the evaluation layer requires jointly passing independent VLM blind recognition, ink-color verification, and upright marker return.

\begin{figure}[!htbp]
\centering
\includegraphics[width=0.96\linewidth]{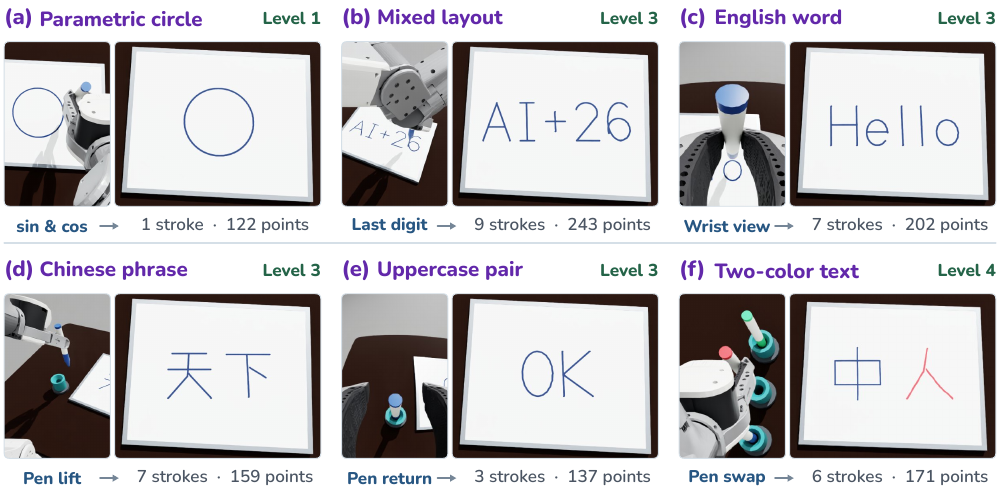}
\caption{\textbf{Frozen-weight dual-arm whiteboard execution gallery.} Each panel pairs manipulation keyframes (left) with the final board view and simulator contact-point count (right): (a)~Level~1 tool-free parametric circle, (b--e)~Level~3 multilingual glyph writing, and (f)~Level~4 dual-color marker swapping and upright return.}
\label{fig:whiteboard_gallery}
\end{figure}

Table~\ref{tab:whiteboard} summarizes results across five showcase levels, and Figure~\ref{fig:whiteboard_gallery} illustrates physical executions from Levels~1, 3, and 4. With all glyph and draftpad helpers disabled, frozen-weight MidRobo autonomously synthesizes a closed 60-segment trigonometric loop at sub-millimeter path tracking accuracy (Level~1). With 2D glyph helpers enabled, the model handles single-pen multilingual text (Level~2), multi-stroke mixed layouts (Level~3), and multi-pen color-switching workflows, orchestrating picking, writing, upright marker return, and color swapping via a Python state machine without cross-color contamination (Level~4). In zero-font freehand drawing with only the inkless preview draftpad enabled (Level~5), visual self-inspection unlocks both block lettering (\code{HI}) and a 17-stroke \code{tiger} sketch where preview-free drawing fails completely.

\begin{table}[!htbp]
\centering
\caption{Frozen-weight dual-arm whiteboard manipulation across five showcase levels (Three-Gate Pass requires joint VLM blind recognition, ink-color verification, and upright marker return; Level~1 reports Thinking \code{ON} / \code{OFF}).}
\label{tab:whiteboard}
\footnotesize
\setlength{\tabcolsep}{4.5pt}
\begin{tabularx}{\linewidth}{@{}L{0.22\linewidth} L{0.28\linewidth} C{0.18\linewidth} Y@{}}
\toprule
\textbf{Showcase Level} & \textbf{Task \& Tool Configuration} & \textbf{Three-Gate Pass} & \textbf{Programmatic Control Behavior} \\
\midrule
\textbf{Level 1 $\cdot$ Tool-Free Parametric Geometry} & Parametric circle ($N{=}5$ per mode, glyph \& draftpad off) & 60.0\% (\code{ON}) / 40.0\% (\code{OFF}) & Autonomously writes 60-segment closed \code{sin/cos} loops with \textbf{0.159--0.169~mm RMS} (2.5~mm threshold). \\
\addlinespace[2pt]
\textbf{Level 2 $\cdot$ Single-Pen Multilingual} & \code{HI}, \code{MidROBO}, \code{2026}, Chinese ``Zhong'' ($N{=}40$, glyph tool on) & \textbf{100.0\%} & Zero errors across Latin letters, digits, and Chinese characters; 100.0\% upright pen return. \\
\addlinespace[2pt]
\textbf{Level 3 $\cdot$ Complex Mixed Text} & \code{AI+26} and multi-stroke 2-char.\ Chinese ($N{=}27$, glyph tool on) & \textbf{85.2\%} & Stable multi-stroke Chinese and symbol mixed layout. \\
\addlinespace[2pt]
\hirow \textbf{Level 4 $\cdot$ Multi-Pen Color Swap} & Dual-color \code{MidROBO}, dual-color Chinese, tri-color \code{A/B/C} ($N{=}11$) & \textbf{100.0\%} & Python state machine orchestrates multi-turn pick, write, return, and color swap (0.0\% cross-color error). \\
\addlinespace[2pt]
\hirow \textbf{Level 5 $\cdot$ Zero-Font Virtual Draftpad} & Freehand \code{HI} and 17-stroke \code{tiger} ($N{=}3$ per task, draftpad on, glyph off) & 100.0\% (\code{HI}) / 33.3\% (\code{tiger}) & Single-pass drawing after inkless self-check reaches 100.0\% blind recognition (0.0\% preview-free baseline). \\
\bottomrule
\end{tabularx}
\end{table}

\FloatBarrier
\begin{tcolorbox}[
enhanced,
colback=midCardBg, colframe=midBorder,
boxrule=0.5pt, borderline west={2.5pt}{0pt}{midSlate}, arc=2.5pt,
left=7pt, right=7pt, top=4.5pt, bottom=4.5pt,
before skip=5pt, after skip=5pt,
fonttitle=\sffamily\bfseries\footnotesize\color{midNavy},
title={Autonomous Level-1 Generated Code Excerpt (Glyph and Draftpad Tools Off; Corresponding to Figure~\ref{fig:whiteboard_gallery}a)}
]
{\ttfamily\scriptsize\raggedright\color{midNavy}%
def draw\_stroke(pts, z\_draw=0.750, z\_up=0.785):\\
\hspace*{1.2em}if not pts: return\\
\hspace*{1.2em}start = (pts[0][0], pts[0][1], z\_up)\\
\hspace*{1.2em}robot.move('L', start, rpy=(0.0, 45.0, 0.0), mode='plan')\\
\hspace*{1.2em}robot.move('L', (start[0], start[1], z\_draw), rpy=(0.0, 45.0, 0.0), mode='linear')\\
\hspace*{1.2em}for px, py in pts[1:]:\\
\hspace*{2.4em}robot.move('L', (px, py, z\_draw), rpy=(0.0, 45.0, 0.0), mode='linear')\\
\hspace*{1.2em}robot.move('L', (pts[-1][0], pts[-1][1], z\_up), rpy=(0.0, 45.0, 0.0), mode='linear')\\[3pt]
cx, cy, radius, N = -0.143, 0.002, 0.060, 60\\
circle\_pts = [(round(cx + radius * math.cos(2 * math.pi * k / N), 4),\\
\hspace*{6.8em}round(cy + radius * math.sin(2 * math.pi * k / N), 4)) for k in range(N + 1)]\\
draw\_stroke(circle\_pts)
}
\end{tcolorbox}

\FloatBarrier
\section{Data Pipeline Specifications and Sample Formats}
\label{app:data_pipeline}

This appendix documents the statistical specifications of the 4.45B four-pillar mid-training corpus and the 0.37B zero-repeat cosine annealing corpus introduced in Section~\ref{sec:data}, the primitive definitions of the unified Python control interface, and verbatim sample excerpts drawn from our production corpora.

\subsection{Loop-Compaction Comparison and Corpus Statistics}
\label{app:pipeline_detail}

\begin{figure}[!htbp]
\centering
\includegraphics[width=0.97\linewidth]{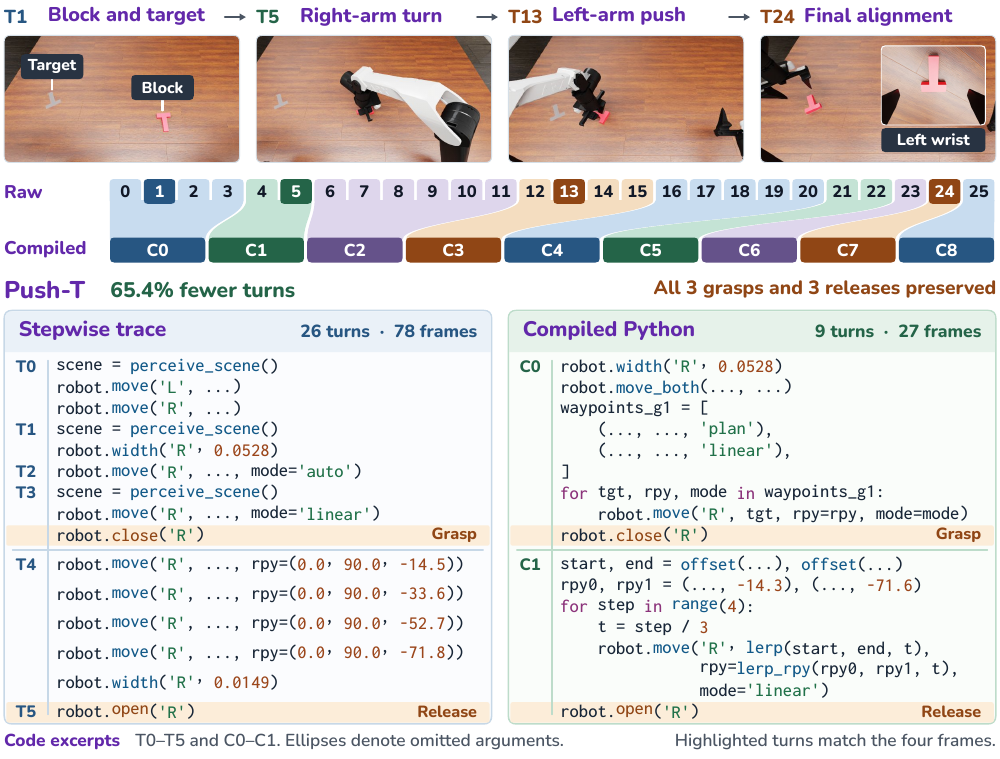}
\caption{\textbf{Deterministic loop compaction on a dual-arm Push-T trajectory.} Top: physical keyframes and turn-folding map compressing 26 raw turns (78 frames) into 9 compiled turns (27 frames) while preserving all 6 grasp/release events. Bottom: raw stepwise actions versus compiled loop-compacted Python.}
\label{fig:loop_sop_showcase}
\end{figure}

Figure~\ref{fig:loop_sop_showcase} compares code and physical keyframes before and after deterministic loop compaction on a dual-arm Push-T trajectory. Complementing the five-stage filtering funnel in Section~\ref{sec:hygiene} (Figure~\ref{fig:data_pipeline}), the $>19.1$M-record raw pool scans 585k embodied episodes (28.4--33.2B+ tokens), $\sim$552k raw reflection traces ($\sim$2.42B+ tokens), $>16.2$M spatial-visual rows ($\sim$11.0B+ tokens), and $>1.78$M code records (37.20B tokens). Tables~\ref{tab:app_pipeline_spec} and~\ref{tab:app_embodiments} summarize the resulting production corpus specifications across both training stages and the per-embodiment token distribution of Embodied Execution (Pillar~\texttt{E}).

\begin{table}[!htbp]
\centering
\caption{Corpus scale, curation rules, and balance specifications for 4.45B main mid-training and 0.37B cosine annealing.}
\label{tab:app_pipeline_spec}
\footnotesize
\setlength{\tabcolsep}{4.5pt}
\begin{tabularx}{\linewidth}{@{}L{0.25\linewidth} L{0.36\linewidth} Y@{}}
\toprule
\textbf{Corpus Dimension} & \textbf{4.45B Main Mid-Training Corpus} & \textbf{0.37B Cosine Annealing Corpus} \\
\midrule
Raw Pool \& Clean Scale & \textbf{79.0--83.8B+ raw} ($>6.4$~TiB) $\rightarrow$ over 41.7B clean reserve $\rightarrow$ 1.91M base records (\texttt{E} 142.6k / \texttt{R} 129.4k / \texttt{U} 1.60M / \texttt{C} 39.6k) & \textbf{299,141 unique records} (subsampled from Stage-4 clean pool) \\
Stage 1--4 Pruned Records & S1: $-89.2$k \texttt{E}, $-55.0$k \texttt{R}, $-764.9$k \texttt{U}, $-945.4$k \texttt{C}; S2: $-42.4$k \texttt{E}, $-1{,}952$ \texttt{U}; S3: $-76.0$k \texttt{E}, $-171.4$k \texttt{U}, $-27.7$k \texttt{C}; S4: $-235.3$k \texttt{E}, $-193.7$k \texttt{R}, $-3{,}330$ CAD (Figure~\ref{fig:data_pipeline}) & Inherits all Stage 1--4 filters under strict $1\times$ cap across 50 embodiments \\
Global Copy Cap & Max 4 copies (mean 1.99) & \textbf{Max 1 copy} (strict zero-repeat) \\
Total Tokens \& Pillar Split & \textbf{4.45B} (\texttt{E} 24.61\% / \texttt{R} 7.24\% / \texttt{U} 32.91\% / \texttt{C} 35.24\%) & \textbf{0.37B} pool (0.35B consumed in 150 steps; 105.2M supervised tokens) \\
Embodiment Balance & 50 embodiments (\texttt{E+R}; 39 in \texttt{E}); Franka 19.0\% of \texttt{E} tokens; 2-arm 39.9\% ep.\ / 63.2\% tok.; \texttt{E+R} $H_{\mathrm{norm}}{=}0.783$ & 50 embodiments (\texttt{E+R}); Franka 20.1\% of \texttt{E} tokens; 2-arm 36.8\% ep.\ / 60.4\% tok. \\
Compilation \& Reasoning & Boilerplate-free loop-compacted Python; state-aware dropout (\texttt{E/R} Turn-0/error/reflect 0\%, routine 15\%; \texttt{C} 20\%; \texttt{U} 0\%) & \textbf{Three-Track Loop Compaction} (Full track: turns $-52.2\%$, tokens $-57.1\%$, 2.515~mm p95 error, 100\% gripper F1) \\
Stratified Slice Stability & 20 sequential 5\% slices; max drift $\le \textbf{1.17}$~pp (pillar), $\le \textbf{0.73}$~pp (Franka) & 10 balanced deciles; max dual-mode drift \textbf{0.064~pp} \\
Decontamination \& Replay & 17.3k benchmark overlaps purged; 10.4\%-pass pseudo-reflections blocked & 100\% AST \& kinematic compliance; simulator replay: LIBERO 100.0\%, bimanual 88.9\% \\
\bottomrule
\end{tabularx}
\end{table}

\begin{table}[!htbp]
\centering
\caption{Token distribution across the 39 active robot embodiments in Embodied Execution (Pillar~\texttt{E}, 1,095.1M tokens; 11 additional embodiments appear exclusively in Pillar~\texttt{R}).}
\label{tab:app_embodiments}
\footnotesize
\setlength{\tabcolsep}{4.5pt}
\begin{tabularx}{\linewidth}{@{}c Y l r r r@{}}
\toprule
\textbf{Rank} & \textbf{Robot Embodiment} & \textbf{Morphology Category} & \thead{\textbf{Pillar \texttt{E}}\\\textbf{Tokens (M)}} & \thead{\textbf{Pillar \texttt{E}}\\\textbf{Share}} & \thead{\textbf{Full (4.45B)}\\\textbf{Share}} \\
\midrule
1 & Franka Panda & Single-arm (Franka-capped) & 180.7 & 16.50\% & 4.06\% \\
2 & Unitree G1 & Bimanual / Humanoid & 153.7 & 14.04\% & 3.45\% \\
3 & Galaxea R1-Lite & Bimanual / Humanoid & 100.0 & 9.13\% & 2.25\% \\
4 & ALOHA AgileX~\cite{zhao2023aloha} & Bimanual / Humanoid & 87.2 & 7.96\% & 1.96\% \\
5 & WidowX (Bridge)~\cite{walke2023bridgedata} & Non-Franka single-arm & 70.3 & 6.42\% & 1.58\% \\
6 & YAM & Bimanual / Humanoid & 65.2 & 5.95\% & 1.47\% \\
7 & Galaxea R1 & Bimanual / Humanoid & 61.0 & 5.57\% & 1.37\% \\
8 & Google EDR & Non-Franka single-arm & 50.7 & 4.63\% & 1.14\% \\
9 & Everyday Robot 7-DoF & Non-Franka single-arm & 36.3 & 3.31\% & 0.82\% \\
10 & ARX5 & Bimanual / Humanoid & 31.8 & 2.90\% & 0.71\% \\
11 & AgiBot A2D~\cite{bu2025agibot} & Bimanual / Humanoid & 30.6 & 2.79\% & 0.69\% \\
12 & OpenArm 7-DoF & Bimanual / Humanoid & 28.9 & 2.64\% & 0.65\% \\
13--39 & Remaining 27 long-tail embodiments & Single- and dual-arm long tail & 198.7 & 18.14\% & 4.47\% \\
\midrule
\hirow \textbf{Total} & \textbf{All 39 Pillar-\texttt{E} Embodiments}$^\dagger$ & \textbf{1-Arm 36.8\% / 2-Arm 63.2\%} & \textbf{1,095.1} & \textbf{100.00\%} & \textbf{24.61\%} \\
\bottomrule
\multicolumn{6}{@{}p{0.985\linewidth}@{}} {\footnotesize $^\dagger$By episode count (142.6k), Pillar~\texttt{E} is 60.1\% 1-arm and 39.9\% 2-arm (bimanual episodes average $2.57\times$ more tokens). Total Franka-family share is capped from $>70\%$ to 19.0\% ($H_{\mathrm{tok}}(\texttt{E})/\ln 39 = 0.776$; $H_{\mathrm{tok}}(\texttt{E})/\ln 50 = 0.727$).}
\end{tabularx}
\end{table}

\FloatBarrier
\subsection{Control Interface Primitive Specification}
\label{app:api_spec}

All training records are serialized in a multimodal conversational JSONL schema with one-to-one aligned top-level \code{messages} and \code{images} fields. Embodied episodes follow a multi-turn \code{system $\rightarrow$ user $\rightarrow$ assistant $\rightarrow$ tool $\rightarrow$ \dots $\rightarrow$ assistant} interaction structure. The \code{system} prompt declares interface constraints and the thinking-mode switch, while the initial \code{user} message provides the task instruction, embodiment specification (a structured \code{[EmbodimentSpec]} key-value header or equivalent natural-language description), multi-view camera frames (such as \code{[cam:head]}, \code{[cam:left\_wrist]}, and \code{[cam:right\_wrist]}), and initial end-effector state JSON. In subsequent turns, each \code{assistant} message emits compact executable Python (preceded by \code{<think>...</think>} when \code{[Thinking: on]} is active), and each \code{tool} message returns updated camera frames alongside a JSON state receipt. Table~\ref{tab:app_api_spec} lists the core primitives.

\begin{table}[!htbp]
\centering
\caption{Core Python control primitives, reasoning-mode switch, and JSON state-receipt specification.}
\label{tab:app_api_spec}
\footnotesize
\setlength{\tabcolsep}{4.5pt}
\begin{tabularx}{\linewidth}{@{}L{0.27\linewidth} L{0.22\linewidth} Y@{}}
\toprule
\textbf{Primitive / Protocol Field} & \textbf{Category} & \textbf{Semantics and Constraints} \\
\midrule
\code{offset(ref, dx, dy, dz)} & Spatial target helper & Specifies 3D relative or absolute target positions in the declared frame (\code{robot\_base}, \code{arm\_base}, or \code{world}). \\
\code{robot.move(arm, pos, rpy, mode)} & Single-arm motion & Drives the designated arm via \code{'plan'} (free-space macro motion) or \code{'linear'} (contact refinement); Euler angles canonicalized to $(-180^\circ, 180^\circ]$. \\
\code{robot.move\_both(cfg\_L, cfg\_R)} & Synchronized bimanual & Drives both arms synchronously, typically inside \code{for} loops over \code{dual\_waypoints} or \code{lerp}/\code{bezier} interpolated paths. \\
\code{robot.open(arm)} / \code{robot.close(arm)} & Gripper actuation & Opens or closes the gripper within physical \code{gripper\_max\_width\_m} limits; loop compaction preserves 100\% gripper-event ordering. \\
\code{anchor}, \code{triangulate}, \code{descend\_until\_contact} & Pure-RGB geometric primitives & Pixel anchoring (\code{anchor(name, u, v, cam)}), multi-view ray triangulation, and contact-guarded descent for pure-RGB mode (Section~\ref{sec:interface}). \\
\code{done()} & Closed-loop termination & Invoked only after inspecting post-action camera frames and state receipts confirming task completion. \\
\code{[Thinking: on / off]} & Dual-mode reasoning tag & System-prompt switch toggling explicit \code{<think>...</think>} visual planning before Python emission (\code{on}) versus direct zero-thought code generation (\code{off}; Section~\ref{sec:dual_thinking}). \\
\code{tool} JSON state receipt & Execution feedback & Returns execution status \code{"ok"}, per-arm gripper and holding feedback (e.g., \code{"gripper":"closed", "holding":true}), and updated multi-view images. \\
\bottomrule
\end{tabularx}
\end{table}

\FloatBarrier
\subsection{Real Sample Excerpts Across All Four Pillars}
\label{app:data_showcase}

The four sample excerpts below are drawn directly from our production corpora (with long waypoint arrays and upstream modules condensed for readability), illustrating Embodied Execution (Pillar~\texttt{E}), Closed-Loop Reflection (Pillar~\texttt{R}), Spatial Understanding (Pillar~\texttt{U}) alongside 3D CAD geometry code, and multi-file Python repository completion (Pillar~\texttt{C}). In Sample Excerpt~1 (Pillar~\texttt{E}), mid-training directly supervises multi-view RGB-to-3D waypoint sequences inside each robot's canonical base frame so the backbone internalizes multi-step kinematic motion sequencing. During downstream cross-simulator evaluation (Section~\ref{sec:eval}), either external RGB-D object coordinates (Sections~\ref{sec:zeroshot_control}--\ref{sec:dual_mode_eval}) or calibrated multi-view pixel triangulation (\code{anchor}/\code{triangulate} in Section~\ref{sec:pure_rgb}) supply metric scale to resolve focal-length and extrinsic-calibration ambiguity under unseen cameras. Sample Excerpt~2 illustrates multi-frame visual failure diagnosis and spatial recovery guidance in Pillar~\texttt{R}, complementing simulator-feedback code recovery traces.

\begin{tcolorbox}[
enhanced, breakable, pad at break*=2mm,
colback=midBlueSoft, colframe=midBlueBorder,
boxrule=0.5pt, borderline west={2.8pt}{0pt}{midBlue}, arc=2.5pt,
left=7pt, right=7pt, top=4.5pt, bottom=4.5pt,
before skip=5pt, after skip=5pt,
fonttitle=\sffamily\bfseries\footnotesize\color{midNavy},
title={Sample Excerpt 1 $\cdot$ Pillar E: Multi-View Bimanual Cloth Folding}
]
{\ttfamily\scriptsize\raggedright\color{midNavy}%
\textbf{[Top-level JSONL]} \{"messages": [... 21 turns ...], "images": [".../head\_t0.jpg", ".../lw\_t0.jpg", ".../rw\_t0.jpg", ...]\}\\[4pt]
\textbf{[0] system:}\\
Control the robot using Unified MidRobo Python API with mixed granularity.\\
Emit concise, syntax-valid Python statements (no 'def window\_*', no 'lambda', no 'try/except').\\
\textbf{[Thinking: on]}\\
Before writing Python calls, reason concisely inside <think>...</think> about visual state and causal constraints; keep Python strictly outside <think>.\\[4pt]
\textbf{[1] user:}\\
Fold clothes.\\
Use agilex\_piper\_bimanual with two 6-DOF arms, L and R. The arm bases are 0.627 m apart, Maximum reach is 0.650 m, maximum gripper opening is 0.075 m, and minimum table z is -0.150 m. Control in robot\_base.\\
RGB-only perception: [cam:head]<image>, [cam:left\_wrist]<image>, [cam:right\_wrist]<image>\\
\{"arm\_initial": \{\\
\hspace*{1.2em}"L": \{"frame": "robot\_base", "gripper": "closed", "xyz\_m": [0.072, 0.313, 0.111], "rpy\_deg": [-108.1, 43.9, -100.2]\},\\
\hspace*{1.2em}"R": \{"frame": "robot\_base", "gripper": "closed", "xyz\_m": [0.046, -0.310, 0.150], "rpy\_deg": [146.4, 82.1, 146.4]\}\}\}\\[4pt]
\textbf{[2] assistant:}\\
<think>\\
The head view shows a dark cloth lying flat on the table, while the left and right wrist views each show closed fingertips beside, rather than gripping, a cloth edge. Both arms descend substantially and travel laterally while turning their wrists, repositioning around the cloth with clearance from its surface. They open only after completing that motion, preparing their fingers to approach separate edges.\\
</think>\\
dual\_waypoints = [\\
\hspace*{1.2em}(offset(None, 0.056, 0.314, 0.058), (-120.9, 31.6, -104.0),\\
\hspace*{1.8em}offset(None, 0.030, -0.309, 0.085), (-161.2, 66.0, -158.7)),\\
\hspace*{1.2em}(offset(None, 0.017, 0.311, 0.012), (-139.0, 21.0, -109.4),\\
\hspace*{1.8em}offset(None, 0.011, -0.306, 0.062), (-156.3, 55.6, -148.2)),\\
\hspace*{1.2em}... \textnormal{\itshape\scriptsize \# 6 synchronized waypoints compacted into one loop}\\
\hspace*{1.2em}(offset(None, -0.096, 0.320, -0.003), (-173.2, -4.5, -145.5),\\
\hspace*{1.8em}offset(None, -0.025, -0.301, 0.056), (-171.0, 43.0, -141.5)),\\
]\\
for tgt\_l, rpy\_l, tgt\_r, rpy\_r in dual\_waypoints:\\
\hspace*{1.2em}robot.move\_both((tgt\_l, rpy\_l, 'plan'), (tgt\_r, rpy\_r, 'plan'))\\
robot.open('L'); robot.open('R')\\[4pt]
\textbf{[3] tool:}\\
{[cam:head]}<image> [cam:left\_wrist]<image> [cam:right\_wrist]<image>\\
\{"ok": true, "arms": \{"L": \{"gripper": "open"\}, "R": \{"gripper": "open"\}\}\} \quad \textnormal{\itshape\scriptsize \# continues until done()}
}
\end{tcolorbox}

\begin{tcolorbox}[
enhanced, breakable, pad at break*=2mm,
colback=midCardBg, colframe=midBorder,
boxrule=0.5pt, borderline west={2.8pt}{0pt}{midSlate}, arc=2.5pt,
left=7pt, right=7pt, top=4.5pt, bottom=4.5pt,
before skip=5pt, after skip=5pt,
fonttitle=\sffamily\bfseries\footnotesize\color{midNavy},
title={Sample Excerpt 2 $\cdot$ Pillar R: Multi-Frame Manipulation Failure Diagnosis and Recovery}
]
{\ttfamily\scriptsize\raggedright\color{midNavy}%
\textbf{[Top-level JSONL]} \{"messages": [system, user, assistant], "images": [".../vifailback\_train/e4/e4d9c9633f919d5e3d850e31.jpg", "... /* 6 chronological real-robot frames */"]\}\\[4pt]
\textbf{[0] system:}\\
{[TaskMode]}\\
mode: embodied\_failure\_diagnosis\\
Inspect the chronological robot manipulation frames and task instruction. Determine whether the execution succeeded or failed, identify the failing subtask and physical failure type, and provide grounded avoidance and corrective recovery actions.\\
\textbf{[Thinking: off]}\\[4pt]
\textbf{[1] user:}\\
{[cam:t0]}<image> [cam:t1]<image> [cam:t2]<image> [cam:t3]<image> [cam:t4]<image> [cam:t5]<image>\\
Task: Use the right arm to grasp the marker in the green cup and draw a black cross mark on the table and then put it into the green cup.\\
Subtasks:\\
1. Move the right arm to approach and align with the green cup.\\
2. Grasp the marker in the green cup.\\
3. Move the right arm to a position above the table.\\
4. Lower the right arm to touch the table with the marker.\\
5. Draw a black cross mark on the table.\\
6. Lift the right arm from the table after drawing.\\
7. Move the right arm to align with the green cup.\\
8. Release the marker into the green cup.\\
Inspect the chronological execution frames. Did a manipulation failure occur? If yes, identify the failing subtask, failure type, failure avoidance cue, and corrective recovery action.\\[4pt]
\textbf{[2] assistant:}\\
\{"outcome": "FAILURE", "failure\_subtask": "1", "failure\_type": "gripper 6d-pose", "avoidance": "Move the right gripper to the left slightly and downward significantly.", "correction": "Move the right gripper to the right significantly and downward significantly."\}
}
\end{tcolorbox}

\begin{tcolorbox}[
enhanced, breakable, pad at break*=2mm,
colback=midBlueSoft, colframe=midBlueBorder,
boxrule=0.5pt, borderline west={2.8pt}{0pt}{midBlue}, arc=2.5pt,
left=7pt, right=7pt, top=4.5pt, bottom=4.5pt,
before skip=5pt, after skip=5pt,
fonttitle=\sffamily\bfseries\footnotesize\color{midNavy},
title={Sample Excerpt 3 $\cdot$ Pillar U and Pillar C: Spatial-Visual QA and Parametric CAD Code}
]
{\ttfamily\scriptsize\raggedright\color{midNavy}%
\textbf{(A) Pillar U $\cdot$ Embodied Spatial Understanding (1 image, 3 messages):}\\
\textbf{[0] system:} [TaskMode] mode: embodied\_spatial\_understanding | Answer accurately and concisely based on the provided image(s), focusing on 3D spatial relations, object affordances, 2D manipulation waypoints, and embodied physical reasoning.\\
\textbf{[1] user:} [cam:view]<image> Is the matte black camera at center to the right of the metallic silver video camera at center from the viewer's perspective? (A) yes (B) no\\
\textbf{[2] assistant:} (A) Correct, you'll find matte black camera at center to the right of metallic silver video camera at center.\\[6pt]
\textbf{(B) Pillar C $\cdot$ Programmatic 3D CAD Geometry \& Repo-Scale Code ([Thinking: off]):}\\
\textbf{[0] system:} You are an expert 3D CAD and geometry programmer writing clean, executable CadQuery Python code. [Thinking: off]\\
\textbf{[1] user:} <image> Generate the CadQuery code needed to create the CAD model for the provided image.\\
\textbf{[2] assistant:}\\
import cadquery as cq\\
wp\_sketch0 = cq.Workplane(cq.Plane(\\
\hspace*{1.2em}cq.Vector(-0.6484, -0.6406, 0.0), cq.Vector(1.0, 0.0, 0.0), cq.Vector(0.0, 0.0, 1.0)))\\
loop0 = (wp\_sketch0.moveTo(1.3984, 0.0).lineTo(1.3984, 1.1188)\\
\hspace*{1.2em}.lineTo(0.0, 1.1188).lineTo(0.0, 0.0).close())\\
solid = wp\_sketch0.add(loop0).extrude(0.5547) \quad \textnormal{\itshape\scriptsize \# alongside multi-file Python repository \& PR traces}
}
\end{tcolorbox}

\begin{tcolorbox}[
enhanced, breakable, pad at break*=2mm,
colback=midCardBg, colframe=midBorder,
boxrule=0.5pt, borderline west={2.8pt}{0pt}{midSlate}, arc=2.5pt,
left=7pt, right=7pt, top=4.5pt, bottom=4.5pt,
before skip=5pt, after skip=5pt,
fonttitle=\sffamily\bfseries\footnotesize\color{midNavy},
title={Sample Excerpt 4 $\cdot$ Pillar C: Multi-File Python Repository Completion}
]
{\ttfamily\scriptsize\raggedright\color{midNavy}%
\textbf{[Top-level JSONL]} \{"messages": [system, user (15 upstream files, 1,584 lines), assistant (296 lines)], "images": []\} \quad \textnormal{\itshape\scriptsize \# 16,575 tokens}\\[4pt]
\textbf{[0] system:}\\
You are an expert software engineer implementing repository modules in python. Study the upstream dependency files carefully and write clean, consistent code that integrates with them.\\
\textbf{[Thinking: off]}\\[4pt]
\textbf{[1] user:}\\
\# Repository: googlefonts/gftools\\
\#\# File: README.md \quad ... \quad \#\# File: Lib/gftools/render\_text/coretext\_backend.py\\
\#\# File: Lib/gftools/render\_text/directwrite\_backend.py \quad ... \quad \#\# File: Lib/gftools/render\_text/freetype\_backend.py\\
... \textnormal{\itshape\scriptsize \# 11 additional upstream repository modules (article.py, constants.py, qa.py, stat.py, ...; 1,584 lines total)}\\[2pt]
\#\# Task\\
Implement \textasciigrave{}Lib/gftools/render\_text/\_\_init\_\_.py\textasciigrave{} (python) in \textasciigrave{}googlefonts/gftools\textasciigrave{} consistent with the upstream files above.\\
Key symbols / entry points: \textasciigrave{}default\_backend\textasciigrave{}, \textasciigrave{}parse\_variations\textasciigrave{}, \textasciigrave{}is\_variable\textasciigrave{}, \textasciigrave{}iter\_fvar\_instances\textasciigrave{}, \textasciigrave{}\_filename\_safe\textasciigrave{}, \textasciigrave{}\_format\_value\textasciigrave{}, \textasciigrave{}\_format\_variations\_suffix\textasciigrave{}, \textasciigrave{}output\_path\_for\textasciigrave{}, \textasciigrave{}output\_dir\_for\_all\textasciigrave{}, \textasciigrave{}output\_dir\_for\_diff\textasciigrave{}\\[4pt]
\textbf{[2] assistant:}\\
\textasciigrave{}\textasciigrave{}\textasciigrave{}python\\
from \_\_future\_\_ import annotations\\
import platform, re, sys \quad \textnormal{\itshape\scriptsize \# verbatim imports condensed onto one line; pathlib.Path, Iterable, Iterator, TTFont, PIL.Image*}\\
DEFAULT\_PPEMS: tuple[int, ...] = (8, 10, 12, 14, 16, 20, 24, 36)\\
ROW\_PADDING, CANVAS\_PADDING, ROW\_VPAD = 6, 12, 2\\[2pt]
def default\_backend() -> str:\\
\hspace*{1.2em}return "coretext" if sys.platform == "darwin" else ("directwrite" if sys.platform == "win32" else "freetype")\\[2pt]
def parse\_variations(spec: str) -> dict[str, float]:\\
\hspace*{1.2em}result: dict[str, float] = \{\}\\
\hspace*{1.2em}for token in (t.strip() for t in spec.split(",") if t.strip()):\\
\hspace*{2.4em}if "=" not in token:\\
\hspace*{3.6em}raise ValueError(f"variation token \{token!r\} missing '='")\\
\hspace*{2.4em}axis, value = (s.strip() for s in token.split("=", 1))\\
\hspace*{2.4em}if len(axis) != 4:\\
\hspace*{3.6em}raise ValueError(f"axis tag must be 4 chars, got \{axis!r\}")\\
\hspace*{2.4em}result[axis] = float(value)\\
\hspace*{1.2em}return result\\[2pt]
... \textnormal{\itshape\scriptsize \# is\_variable, iter\_fvar\_instances, and path helpers (\_filename\_safe, output\_path\_for, output\_dir\_for\_*) omitted}\\[2pt]
def render\_waterfall(font\_path: Path, text: str, *, ppems: Iterable[int] = DEFAULT\_PPEMS,\\
\hspace*{2.4em}variations: dict[str, float] | None = None, backend: str | None = None) -> Image.Image:\\
\hspace*{1.2em}backend = backend or default\_backend(); render\_row = \_load\_backend(backend)\\
\hspace*{1.2em}ascent\_du, descent\_du, upem = \_font\_line\_metrics(font\_path)\\
\hspace*{1.2em}rows = []\\
\hspace*{1.2em}for ppem in ppems:\\
\hspace*{2.4em}ascent\_px, descent\_px = int(round(ascent\_du * ppem / upem)), int(round(descent\_du * ppem / upem))\\
\hspace*{2.4em}rows.append(render\_row(font\_path, text, ppem, variations,\\
\hspace*{3.6em}target\_height=ascent\_px + descent\_px + ROW\_VPAD * 2, baseline\_y=ascent\_px + ROW\_VPAD))\\
\hspace*{1.2em}canvas = \_compose\_waterfall(rows); \_annotate\_platform(canvas, backend)\\
\hspace*{1.2em}return canvas \quad \textnormal{\itshape\scriptsize \# followed by \_font\_line\_metrics, \_load\_backend, \_compose\_waterfall, diff\_image, \& save\_animation}\\
\textasciigrave{}\textasciigrave{}\textasciigrave{}
}
\end{tcolorbox}

\end{document}